\documentclass{article}
\usepackage{iclr2027_conference,times}
\iclrfinalcopy 

\usepackage{amsmath,amsfonts,bm}

\def\eqref#1{equation~\ref{#1}}

\def\1{\bm{1}}

\def\vone{{\bm{1}}}

\def\va{{\bm{a}}}

\def\vg{{\bm{g}}}
\def\vh{{\bm{h}}}

\def\vn{{\bm{n}}}

\def\vu{{\bm{u}}}
\def\vv{{\bm{v}}}

\def\vx{{\bm{x}}}

\def\vz{{\bm{z}}}

\def\mA{{\bm{A}}}
\def\mB{{\bm{B}}}
\def\mC{{\bm{C}}}

\def\mG{{\bm{G}}}
\def\mH{{\bm{H}}}
\def\mI{{\bm{I}}}
\def\mJ{{\bm{J}}}

\def\mN{{\bm{N}}}

\def\mP{{\bm{P}}}

\def\mU{{\bm{U}}}
\def\mV{{\bm{V}}}

\def\mZ{{\bm{Z}}}

\DeclareMathAlphabet{\mathsfit}{\encodingdefault}{\sfdefault}{m}{sl}
\SetMathAlphabet{\mathsfit}{bold}{\encodingdefault}{\sfdefault}{bx}{n}

\def\gR{{\mathcal{R}}}

\newcommand{\R}{\mathbb{R}}

\newcommand{\MCR}{MCR$^2$}

\usepackage{amsthm}

\usepackage{amsmath,amssymb,amsthm,bm,booktabs,float,graphicx,multirow,placeins,wrapfig,xcolor}
\usepackage{colortbl}
\usepackage{hyperref}
\definecolor{citationblue}{RGB}{0,0,255}
\definecolor{referencebluegreen}{RGB}{38,119,138}
\definecolor{urlviolet}{RGB}{105,91,156}
\definecolor{gainblue}{RGB}{36,92,153}
\definecolor{gainred}{RGB}{189,81,71}

\hypersetup{
  pdftitle={Elastic Coding: Robust Maximal Coding Rate Reduction under Label Noise},
  pdfauthor={Menghui Zhou, Vitaveska Lanfranchi, Po Yang},
  colorlinks=true,
  citecolor=citationblue,
  linkcolor=referencebluegreen,
  urlcolor=urlviolet
}
\usepackage{url}

\newtheorem{cnproposition}{Proposition}
\newtheorem{cncorollary}{Corollary}

\title{Elastic Coding: Robust Maximal Coding Rate\\Reduction under Label Noise}

\author{\parbox{\dimexpr\textwidth-2\tabcolsep\relax}{\centering
\textbf{Menghui Zhou\quad Vitaveska Lanfranchi\quad Po Yang}\\
\normalfont School of Computer Science, University of Sheffield\\
{\small\ttfamily\{menghui.zhou,v.lanfranchi,po.yang\}@sheffield.ac.uk}
}}

\begin{document}
\maketitle
\lhead{} 

\begin{abstract}
	The recently introduced principle of Maximal Coding Rate Reduction (\MCR{}) aims to learn discriminative, low-dimensional structures from high-dimensional data. It has attracted growing attention for its role in diverse applications and the principled design of effective and mathematically interpretable deep neural networks. One of its most remarkable properties is its striking empirical robustness to label noise. However, the underlying mechanisms and limits of this robustness remain poorly understood. In this work, we present the first systematic investigation of \MCR{} robustness to label corruption.
	First, we show that sample-wise normalisation in \MCR{} plays a crucial role in robustness by limiting the influence of individual samples on the overall representation structure. Consequently, corruption affecting a small fraction of labels has a limited impact on this structure, allowing \MCR{}'s structure-based compression mechanism to remain effective. We then reveal when and why this robustness fails: intuitively, failure occurs when the underlying structure of corrupted samples overwhelms that of clean samples. We formally characterise this phenomenon through a clean-dominance gap, showing that concentrated corruption can create an off-class subspace whose spectral strength rivals or exceeds that of the clean subspace, leading to competing class-compression directions. Finally, our theoretical analysis motivates a new method, termed Elastic Coding, to address this failure. By decomposing the \MCR{} gradient, we identify the component of class compression that directly opposes label-independent global expansion. Elastic Coding therefore adaptively relaxes class compression when this conflict becomes excessive. Experiments across multiple datasets with structured and real-world label noise demonstrate that Elastic Coding achieves the best performance among the compared baselines in most evaluated settings.
\end{abstract}

\section{introduction}

Over the past decade, deep learning has transformed natural language
processing~\citep{katz2024gpt,team2024gemini,guo2025deepseek},
biology~\citep{abramson2024accurate,oh2022learn}, game
playing~\citep{wurman2022outracing,fukaya2024evaluation}, and
robotics~\citep{kaufmann2023champion,desouza2002vision}. Much of this
progress, however, has come from empirical design. Networks are often
developed through iterative experimentation, trained from random
initialisation by backpropagation~\citep{Back-Prop,groenendijk2023geometric},
and deployed as effective but difficult-to-interpret models~\citep{chan2022redunet}.
They can also be sensitive to simple
transformations~\citep{azulay2018deep,engstrom2017rotation}, vulnerable
to adversarial perturbations~\citep{szegedy2013intriguing}, prone to
catastrophic forgetting~\citep{catastrophic,delange2021continual,Wu-CVPR2021},
and capable of memorising arbitrary labels~\citep{ZhangBeHaReVi17}.
These limitations expose a gap between empirical success and principled
understanding.

Theoretical research has illuminated overparameterisation~\citep{arora2019implicit},
optimisation dynamics~\citep{gidel2019implicit}, expressive
power~\citep{Rolnick-2017,hanin2017universal}, and
generalisation~\citep{BartlettFoTe17,Golowich-2017}. Yet many analyses
rely on idealised settings, such as shallow
networks~\citep{zhang2019learning,Mei-2019} or infinite-width
limits~\citep{allen2019convergence,buchanan2020deep}, while others
explain individual mechanisms such as dropout~\citep{cavazza2018dropout}.
These insights offer limited guidance on what representations practical
networks should learn. Model development therefore continues to rely
heavily on empirical search, including neural architecture
search~\citep{NAS-1,Baker2017DesigningNN} and automated machine
learning~\citep{automl}. This gap motivates a principle for designing
the structure of learned representations.

The \emph{Maximal Coding Rate Reduction} (\MCR{}) principle~\citep{yu2020learning} shifts attention from \emph{why} a network can fit data to \emph{what} structure its representation should learn. It maximises the gap between the coding rate of the full dataset and the average coding rate of its classes, encouraging diverse features across classes and compact structure within each class (Figure~\ref{fig:MCR2}). Its original formulation encompasses supervised, self-supervised, and unsupervised representation learning. Subsequent work has applied rate reduction to unsupervised representation learning and image clustering~\citep{tong2022unsupervised,chu2024image}, incremental learning~\citep{Wu-CVPR2021}, and joint discriminative and generative modelling~\citep{dai2022ctrl}. The principle has also guided interpretable architectures, from ReduNet's unrolled optimisation~\citep{chan2022redunet} to sparse-rate-reduction transformers~\citep{yu2023white,yu2024white}. More recently, \citet{buchanan2026principles} further develop this line of research toward a mathematical theory of memory based on \MCR{}.

We argue that one promising practical property of \MCR{} is its remarkable empirical
robustness to label noise: it retains strong performance even when $50\%$
of the training labels are corrupted~\citep{yu2020learning}. Yet \MCR{}
was not designed specifically for noisy supervision, nor does it identify
or correct mislabeled examples. Its robustness therefore appears to
emerge from the coding-rate objective itself. This observation raises
three questions: what gives rise to this robustness, when does it break
down, and can these insights guide a better method for learning with
noisy labels?

To the best of our knowledge, this is the first systematic investigation
of \MCR{}'s robustness to label noise. Our main contributions are
summarised as follows:

\begin{enumerate}
\item \textbf{We explain why \MCR{} can tolerate many incorrect labels.}

This robustness arises in part because \MCR{} preserves feature diversity independently of labels and normalises each example to limit its individual influence. Building on these properties, we show under a simplified representation model that dispersed errors can leave the true class structure stronger than any individual competing class.

\item \textbf{We identify when concentrated errors can undermine this robustness.}

Even at the same noise rate, errors concentrated in one competing class can build a structure strong enough to rival or overtake the matching true class. We formalise this competition through a clean-dominance condition, showing why robustness depends on how errors are distributed, as well as how many occur.

\item \textbf{We introduce Elastic Coding to make class compression more flexible.}

Motivated by this competition, we propose Elastic Coding, which adaptively adjusts how strongly examples sharing an observed label are compressed together, relaxing this pressure when it conflicts with preserving feature diversity.  The method requires neither clean labels nor a specified noise model. Experiments with structured and real-world label noise show improvements over \MCR{} and the best performance among the compared methods in most evaluated settings.
\end{enumerate}

\section{Theory and Elastic Coding}
\label{sec:method}

\paragraph{The MCR$^2$ objective.}
\begin{wrapfigure}{r}{0.4\textwidth}
\centering
\includegraphics[width=\linewidth]{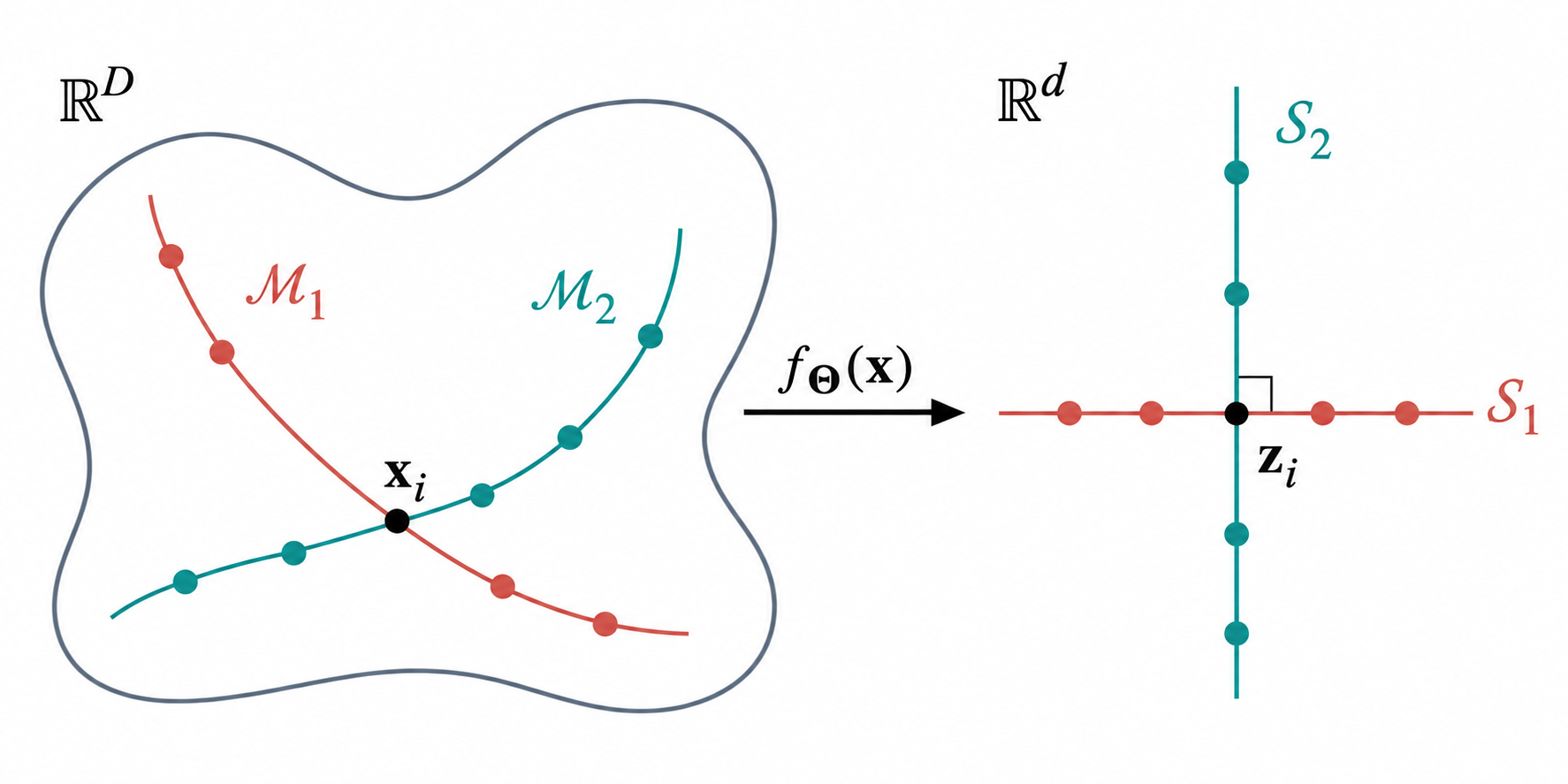}
\caption{Illustration of \MCR{}.}
\label{fig:MCR2}
\end{wrapfigure}
MCR$^2$ learns features that separate classes while preserving structure within each class. Rather than requiring every class to collapse to a single point, it encourages each class to occupy a compact, low-dimensional subspace. Its objective combines global expansion, which spreads the features across the representation space, with class compression, which brings features assigned to the same class into a smaller subspace (Figure~\ref{fig:MCR2}). This distinction matters under label noise: expansion is independent of class assignments, whereas compression uses the observed labels.

Let $\mZ=[\vz_1,\ldots,\vz_m]\in\R^{d\times m}$ be the features of $m$ training examples from $K$ classes. The class selector $\bm\Pi_k$ is diagonal, with a one for each example assigned to class $k$. We write $m_k=\operatorname{tr}(\bm\Pi_k)$ and $\mZ_k\mZ_k^\top=\mZ\bm\Pi_k\mZ^\top$. The coding-rate reduction objective is
\begin{equation}
\Delta\gR(\mZ,\bm\Pi)
=\underbrace{\frac12\log\det(\mI_d+\alpha\mZ\mZ^\top)}_{\gR(\mZ)}
-\underbrace{\sum_{k=1}^K\frac{m_k}{2m}\log\det(\mI_d+\alpha_k\mZ_k\mZ_k^\top)}_{\gR_c(\mZ\mid\bm\Pi)},
\label{eq:MCR}
\end{equation}
where $\alpha=d/(m\epsilon^2)$, $\alpha_k=d/(m_k\epsilon^2)$, and $\epsilon$ is the coding precision~\citep{yu2020learning,chan2022redunet}. The first term expands the representation as a whole. The second compresses each observed class. Their difference favours separated, low-dimensional class structure (Figure~\ref{fig:MCR2}). The encoder output $\vh_i=f_\theta(\vx_i)$ is normalised sample by sample:
\begin{equation}
\vz_i=\vh_i/\lVert\vh_i\rVert_2,\qquad \lVert\vz_i\rVert_2=1.
\label{eq:feature-normalization-cn}
\end{equation}
With noisy labels, the model uses $\widetilde y_i$ and the corresponding selector $\widetilde{\bm\Pi}$ in Eq.~(\ref{eq:MCR}). For fixed features, this changes class compression but leaves global expansion unchanged. An observed class may therefore contain features from several true classes.

To interpret the coding rate, let $\rho_\ell$ be the eigenvalues of $\mZ\mZ^\top$: then $\gR=\frac12\sum_\ell\log(1+\alpha\rho_\ell)$. With total feature energy fixed by normalisation, spreading energy over more directions increases this rate. Global expansion favours such diversity, while class compression favours concentrating each observed class into fewer directions. Wrong labels can therefore ask the model to compress distinct semantic structures together.

\subsection{Why dispersed label errors can be tolerated}
\label{sec:transition-spectrum-cn}
We first examine why dispersed label errors need not erase the clean class signal. We begin with sample-wise normalisation, which prevents an individual mislabeled example from dominating through its norm. The matrix determinant lemma gives the following bound. Its proof is in Appendix~\ref{app:proof-bounded-influence-cn}.
\begin{cnproposition}[Bounded single-example influence]
\label{prop:bounded-influence-cn}
If $\mA\succeq\mI$, $\beta\geq0$, and $\lVert\vz\rVert_2\leq1$, the increment from adding $\vz$ satisfies
\begin{equation}
0\leq\delta\gR(\vz,\mA)
=\frac12\log(1+\beta\vz^\top\mA^{-1}\vz)
\leq\frac12\log(1+\beta).
\label{eq:bounded-influence-cn}
\end{equation}
\end{cnproposition}

Normalisation prevents a single example from contributing arbitrarily large energy through its norm. It does not prevent many unit-length examples from collectively building a strong off-class direction; their distribution matters next.

To study many errors, let $T_{kj}=\Pr(\widetilde y=j\mid y=k)$ be the label-transition matrix and let $\bm\Sigma_k=\mathbb E[\vz\vz^\top\mid y=k]$ be the uncentered feature second moment of true class $k$. The second moment of observed class $j$ is a mixture:
\begin{equation}
\widetilde{\bm\Sigma}_j=\sum_{k=1}^K q_{k\mid j}\bm\Sigma_k,
\qquad q_{k\mid j}=\Pr(y=k\mid\widetilde y=j).
\label{eq:noisy-second-moment-general-cn}
\end{equation}
Thus, the question is how strongly each true-class direction contributes to an observed class. Under a tractable fixed-feature model, the rate-reduction signal has a simple form.
\begin{cnproposition}[Transition-spectrum attenuation]
\label{prop:transition-spectrum-cn}
Suppose classes are balanced, $T$ is doubly stochastic, and $\bm\Sigma_k=\mP_k/r$ for pairwise orthogonal rank-$r$ projectors $\mP_k$. Holding these moments fixed, the second-order expansion for small $\gamma=d/\epsilon^2$ is
\begin{equation}
\Delta\gR_T=\frac{\gamma^2}{4Kr}
\left\lVert T-\frac1K\vone\vone^\top\right\rVert_F^2+O(\gamma^3).
\label{eq:transition-spectrum-rate-cn}
\end{equation}
\end{cnproposition}

The matrix $K^{-1}\vone\vone^\top$ assigns every observed label with equal probability, regardless of the true class. The squared distance from this matrix measures the remaining second-order rate-reduction signal under the stated model. It need not measure correct class naming: a consistent permutation of all class names preserves the sample groups and the objective.

For forced symmetric flips, a label remains correct with probability $1-\eta$ and otherwise changes uniformly to one of the other $K-1$ classes.
\begin{cncorollary}[Uniform-flip threshold]
\label{cor:symmetric-threshold-cn}
The second-order class signal is scaled by $\bigl(1-K\eta/(K-1)\bigr)^2$ and vanishes at $\eta=(K-1)/K$.
\end{cncorollary}
At that threshold, an observed label is independent of the true class. Below it, each particular wrong class receives probability $\eta/(K-1)$, while the correct class receives $1-\eta$. Dispersed errors can therefore leave the clean direction stronger. These statements describe fixed features under the stated approximation. They do not guarantee that training recovers those features. Proofs and direct checks are in Appendices~\ref{app:proof-transition-spectrum-cn} and~\ref{app:theory-checks}.

\subsection{When an off-class subspace takes over}
\label{sec:ambiguity-valley-cn}
We next examine when concentrated errors can overturn the clean class direction. Consider an observed class with clean-aligned features $\mC_j$ and contaminating features $\mN_j$. Set $\alpha_j=d/(\widetilde m_j\epsilon^2)$ and $\mA_j=\mI+\alpha_j\mC_j\mC_j^\top$. The additional class coding rate is
\begin{equation}
\delta\gR_c(\mN_j)=\frac12\log\det(\mI+\alpha_j\mN_j^\top\mA_j^{-1}\mN_j).
\label{eq:group-strain-cn}
\end{equation}
We call this increment \emph{coding strain}. The inverse $\mA_j^{-1}$ discounts directions already populated by $\mC_j$. A new orthogonal direction is not discounted. Several mislabeled examples aligned in the same off-class direction can therefore create a competing subspace. Appendix~\ref{app:additional-method-details} gives the directional decomposition.

Under the same orthogonal, isotropic model as Proposition~\ref{prop:transition-spectrum-cn}, the competition is exact.
\begin{cnproposition}[Observed-class subspace competition]
\label{prop:subspace-competition-cn}
For observed class $j$, $\widetilde{\bm\Sigma}_j$ has eigenvalue $q_{k\mid j}/r$ on the true-class subspace $\mathcal S_k=\operatorname{range}(\mP_k)$, each with multiplicity $r$. Its class rate is
\begin{equation}
\frac12\log\det(\mI+\gamma\widetilde{\bm\Sigma}_j)
=\frac r2\sum_{k=1}^K\log\!\left(1+\frac{\gamma q_{k\mid j}}{r}\right).
\label{eq:class-rate-spectrum-cn}
\end{equation}
The matching subspace $\mathcal S_j$ is uniquely leading exactly when
\begin{equation}
g_j=\frac1r\left(q_{j\mid j}-\max_{k\ne j}q_{k\mid j}\right)>0.
\label{eq:clean-dominance-gap-cn}
\end{equation}
\end{cnproposition}
A positive gap means that the clean direction exceeds every individual competitor. A negative gap means that some off-class direction is stronger.

The comparison is with the strongest individual competitor, not all corrupted examples pooled together: different orthogonal subspaces contribute separate eigenvalues. Thus, the clean component can remain leading even when it accounts for less than half of an observed class.

For cyclic span-$s$ noise, each flipped label is assigned to one of the next $s$ classes.
\begin{cncorollary}[Span-noise threshold]
\label{cor:span-threshold-cn}
The gap is $g^{(s)}=(1-\eta-\eta/s)/r$. The clean subspace is uniquely leading if and only if $\eta<s/(s+1)$.
\end{cncorollary}

For example, with ten balanced classes and $50\%$ uniform wrong-label flips, an observed class contains a clean fraction $0.5$ and a fraction $0.5/9\approx0.056$ from each rival. With one-rival cyclic flips at the same rate, the clean and rival fractions are both $0.5$, giving a tie. For span-2 noise, the tie occurs at $\eta=2/3$, when the clean component and each of two rivals have weight $1/3$.

Spreading a fixed amount of noise over more classes weakens each competitor. The condition identifies the leading direction of a fixed representation, not the outcome of nonconvex training. Appendix~\ref{app:theory-checks} tests this prediction.

\subsection{Elastic Coding: relaxing conflicting compression}
\label{sec:elastic-coding-cn}

The spectral analysis motivates examining class compression, but does not justify the conflict statistic as an estimator of the clean-dominance gap. Under exact orthogonal isotropy, both coding gradients are radial and their tangent projections vanish even when the gap is negative. Thus, losing clean dominance need not activate the controller. We instead use the two gradients in Eq.~(\ref{eq:MCR}) as a label-free optimisation diagnostic; Appendix~\ref{app:mechanism-controls} tests its relationship to spectral competition and includes clean-data controls.
 For an example $i$ with observed label $j$, let $\mG=\mI+\alpha\mZ\mZ^\top$ and $\mC_j=\mI+\alpha_j\widetilde{\mZ}_j\widetilde{\mZ}_j^\top$. Then
\begin{equation}
\nabla_{\vz_i}\Delta\gR=\alpha(\mG^{-1}-\mC_j^{-1})\vz_i.
\label{eq:mcr-gradient-cn}
\end{equation}
The first term expands features independently of labels. The second compresses examples grouped by their observed label. Normalisation determines which part of these updates reaches the encoder. With $\vz_i=\vh_i/\lVert\vh_i\rVert_2$, the chain rule gives
\begin{equation}
\nabla_{\vh_i}\Delta\gR
=\frac{1}{\lVert\vh_i\rVert_2}(\mI-\vz_i\vz_i^\top)\nabla_{\vz_i}\Delta\gR.
\label{eq:tangent-gradient-cn}
\end{equation}
The projection removes the radial component, which would change the feature norm rather than its direction.

Geometrically, each normalised feature lies on a unit sphere. Moving directly outward leaves its normalised direction unchanged; only motion along the sphere changes the representation to first order.

\begin{figure}[t]
\centering
\includegraphics[width=\linewidth]{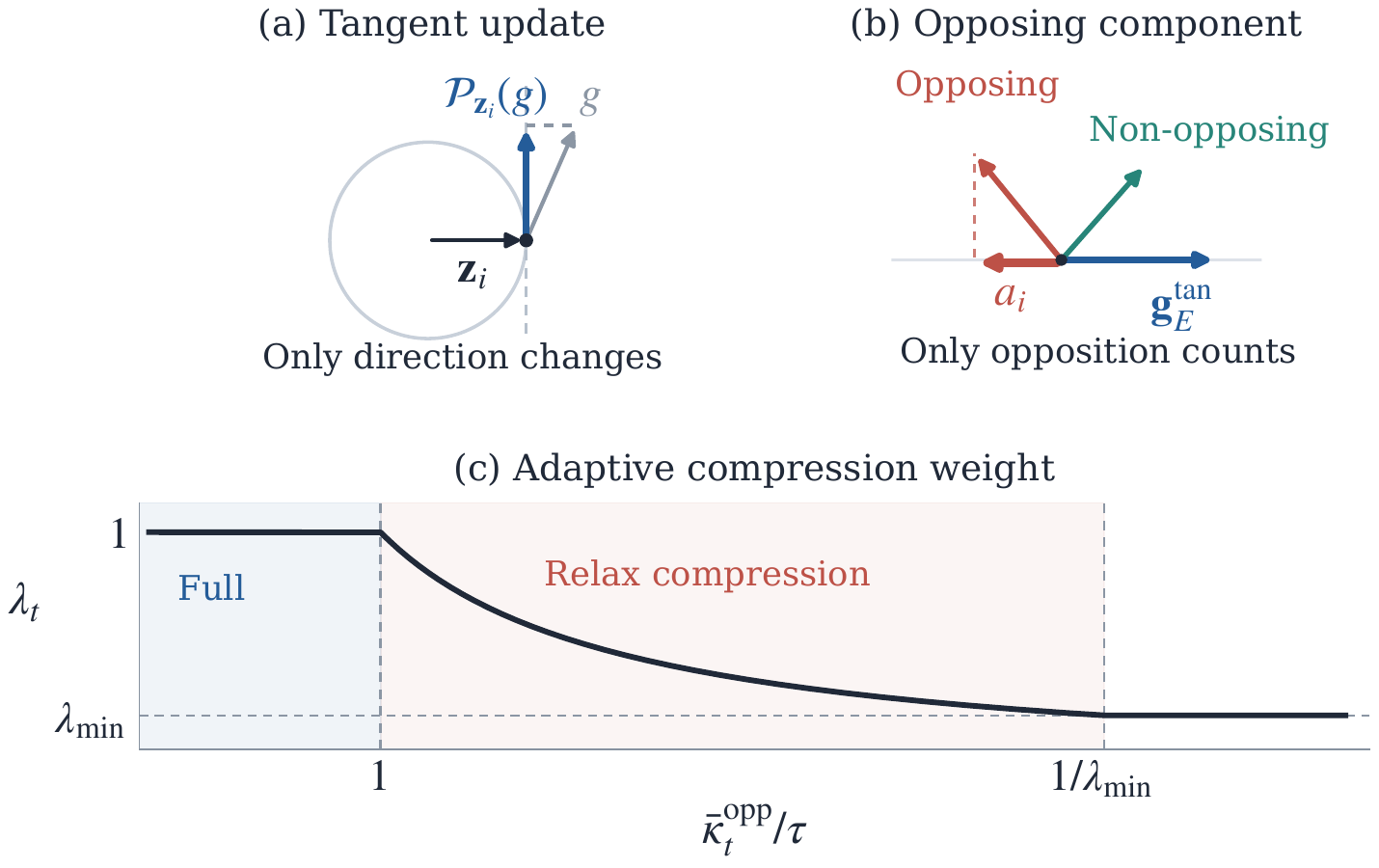}
\caption{Elastic Coding mechanism. (a) Tangent update. (b) Opposing compression. (c) Adaptive compression weight.}
\label{fig:elastic-coding-mechanism-cn}
\end{figure}

We therefore compare expansion and compression after the same tangent projection. Writing $\mathcal P_{\vz_i}(\vg)=(\mI-\vz_i\vz_i^\top)\vg$, their feature-level ascent directions are
\begin{equation}
\vg_{E,i}^{\mathrm{tan}}=\mathcal P_{\vz_i}(\alpha\mG^{-1}\vz_i),
\qquad
\vg_{C,i}^{\mathrm{tan}}=-\mathcal P_{\vz_i}(\alpha\mC_j^{-1}\vz_i).
\label{eq:tangent-components-cn}
\end{equation}
The minus sign comes from subtracting the class rate in the objective. Both vectors are computed from the same minibatch and require only observed labels. Figure~\ref{fig:elastic-coding-mechanism-cn} illustrates the projection and their possible conflict.

We measure only compression that points against expansion. With a small numerical constant $\delta>0$, define
\begin{align}
s_{i,t}&=\frac{\langle\vg_{E,i}^{\mathrm{tan}},\vg_{C,i}^{\mathrm{tan}}\rangle}{\lVert\vg_{E,i}^{\mathrm{tan}}\rVert_2\lVert\vg_{C,i}^{\mathrm{tan}}\rVert_2+\delta},
\label{eq:direction-cosine-cn}\\
a_{i,t}&=\lVert\vg_{C,i}^{\mathrm{tan}}\rVert_2[-s_{i,t}]_+,
\label{eq:opposing-component-cn}\\
\kappa_t^{\mathrm{opp}}&=\frac{\lVert(a_{1,t},\ldots,a_{m,t})\rVert_2}{\lVert\mG_E^{\mathrm{tan}}\rVert_F+\delta}.
\label{eq:compression-dominance-cn}
\end{align}
Here $\mG_E^{\mathrm{tan}}$ collects the tangent expansion gradients for the minibatch, $\va_t=(a_{1,t},\ldots,a_{m,t})^\top$, and $[x]_+=\max(x,0)$. Compatible and orthogonal compression do not increase $\kappa_t^{\mathrm{opp}}$. This distinction avoids weakening a large compression update simply because of its magnitude: the update must also oppose expansion. We smooth minibatch fluctuations using
\begin{equation}
\bar\kappa_t^{\mathrm{opp}}=\beta\bar\kappa_{t-1}^{\mathrm{opp}}+(1-\beta)\kappa_t^{\mathrm{opp}},
\label{eq:conflict-ema-cn}
\end{equation}
where $\beta\in[0,1)$ sets the amount of smoothing. The compression weight and training objective are
\begin{equation}
\lambda_t=\operatorname{clip}\!\left(\frac{\tau}{\bar\kappa_t^{\mathrm{opp}}},\lambda_{\min},1\right),
\qquad
\Delta\gR_{\mathrm E}=\gR-\lambda_t\gR_c.
\label{eq:elastic-coefficient-cn}
\end{equation}
The weight is held constant during the encoder update. When opposition is weak, $\lambda_t=1$ and the objective is ordinary MCR$^2$. Stronger opposition reduces class compression while retaining global expansion. The floor $\lambda_{\min}$ keeps compression active.

For intuition, with $\tau=1$, a smoothed conflict ratio of $2$ gives $\lambda_t=0.5$ when the floor is inactive: stronger measured opposition leads to weaker compression. Opposition selects the weight, but that global weight scales the entire compression term, including its compatible components; the method does not remove only the conflicting directions.

\begin{cnproposition}[Control of opposing compression]
\label{prop:elastic-control-cn}
If the moving-average lag is ignored and $\lambda_{\min}=0$, then
\begin{equation}
\lambda_t\lVert(a_{1,t},\ldots,a_{m,t})\rVert_2
\leq\tau\lVert\mG_E^{\mathrm{tan}}\rVert_F+\tau\delta.
\label{eq:gradient-bound-cn}
\end{equation}
\end{cnproposition}
The proof is in Appendix~\ref{app:proof-elastic-control-cn}. The bound describes the simplified rule. With a moving average, the weight responds to recent conflict rather than only the current minibatch. A positive floor also prevents compression from being reduced arbitrarily. The proposition therefore does not guarantee the same bound for every update of the full training procedure.

\paragraph{Training procedure.}
Each iteration first computes normalised features and the two coding rates. It then obtains their tangent gradients, measures their alignment, and updates the smoothed conflict ratio. The resulting weight is held fixed while differentiating the weighted objective with respect to the encoder parameters. This prevents the encoder update from also differentiating through the rule that selects $\lambda_t$. The threshold $\tau$ determines how much opposing compression is tolerated, while $\lambda_{\min}$ preserves a minimum amount of class compression. If the smoothed conflict is zero, the weight is set to one, consistent with the limit of Eq.~(\ref{eq:elastic-coefficient-cn}).

Elastic Coding does not identify which individual labels are wrong. Its signal measures a conflict between two objective terms, so it can also respond to difficult clean examples. The intended effect is to preserve global expansion while limiting compression that works against it. Appendix~\ref{app:additional-method-details} gives the gradient derivation and a class-adaptive extension. The experiments below evaluate the global weighting rule.

\paragraph{Implementation settings.}
For the Table~\ref{tab:conflict-elastic-cifar10-cn}--\ref{tab:broader-structured-results-cn} experiments, we use $\tau=1$, $\beta=0.9$, $\lambda_{\min}=0.05$, and $\delta=10^{-12}$, initialise the EMA with the first measured ratio, and set $\epsilon^2=d/(3\sqrt K)$. These values are fixed across datasets. Appendix~\ref{app:reproducibility} provides the complete settings and their selection limitations.

\section{Experiments}
\label{sec:experiments-cn}
We examine three questions: whether adaptive compression improves over a fixed weight of $0.5$, how gradient conflict relates to class-subspace competition, and how the methods compare across datasets and random seeds. Tables~\ref{tab:conflict-elastic-cifar10-cn}--\ref{tab:broader-structured-results-cn} use $d=512$, $\epsilon^2=d/(3\sqrt K)$, and no dropout. Elastic Coding uses the same $\tau=1$, $\beta=0.9$, $\lambda_{\min}=0.05$, and $\delta=10^{-12}$ throughout these comparisons. Appendix~\ref{app:reproducibility} specifies the architecture, loss variants, coefficients, and evaluation pipeline.

\subsection{Evaluation metrics}
\label{sec:evaluation-protocol-cn}
For a frozen encoder, \emph{clean-centroid probe accuracy} measures whether the representation retains true class structure. Using clean training labels only for this diagnostic, we form
\begin{equation}
\bm\mu_k=\frac{1}{|\{i:y_i=k\}|}\sum_{i:y_i=k}\vz_i,
\qquad
\widehat y(\vx)=\arg\max_k\frac{f_\theta(\vx)^\top\bm\mu_k}{\lVert f_\theta(\vx)\rVert_2\lVert\bm\mu_k\rVert_2}.
\label{eq:clean-centroid-probe-cn}
\end{equation}
\emph{Observed-centroid accuracy} instead fits centroids using only the observed training labels $\widetilde y_i$. Both are evaluated against clean test labels. In Tables~\ref{tab:conflict-elastic-cifar10-cn} and~\ref{tab:mechanism-summary}, we compute both readouts from the \emph{same deterministic training-feature cache} and test features for each checkpoint, eliminating the earlier difference between augmented and unaugmented training-feature extraction. Clean labels do not enter training, weight adaptation, or the loss-based scheduler. The clean probe is a representation diagnostic, not a deployable classifier under noisy supervision.

\subsection{Adaptive versus fixed compression on CIFAR-10}
\label{sec:elastic-coding-experiment-cn}
We compare MCR$^2$ ($\lambda=1$), fixed $\lambda=0.5$, and Elastic Coding. Span-2 noise replaces each selected label by one of the next two class indices with equal probability. All nine rates from $10\%$ to $90\%$ use model/noise seed 42, the same ResNet-18 encoder, batch size 1000, Adam with initial rate $10^{-3}$ and weight decay $5\times10^{-4}$, and the same loss-based scheduling and stopping rules. No per-noise-rate weight is selected from test results. These are single-run controls, separate from the five-seed Table~\ref{tab:broader-structured-results-cn} study.

\begin{table}[!htbp]
\centering
\footnotesize
\setlength{\tabcolsep}{3pt}
\caption{CIFAR-10 span-2 noise: matched centroid readouts (\%). Both readouts use one deterministic training-feature cache per checkpoint and the same test features. Each configuration has one run (seed 42). Bold marks the largest value within each readout and noise rate.}
\label{tab:conflict-elastic-cifar10-cn}
\begin{tabular*}{\linewidth}{@{\extracolsep{\fill}}l*{9}{r}@{}}
\toprule
Method & $10\%$ & $20\%$ & $30\%$ & $40\%$ & $50\%$ & $60\%$ & $70\%$ & $80\%$ & $90\%$ \\
\midrule
\multicolumn{10}{l}{\textit{Observed-label centroid test accuracy}} \\
MCR$^2$ & $86.79$ & $81.73$ & $80.43$ & $78.07$ & $70.34$ & $60.26$ & $14.28$ & $3.46$ & $3.94$ \\
Fixed $\lambda=0.5$ & $81.09$ & $85.00$ & $76.91$ & $70.38$ & $58.96$ & $46.48$ & \cellcolor{black!5}$\mathbf{26.27}$ & \cellcolor{black!5}$\mathbf{10.96}$ & \cellcolor{black!5}$\mathbf{4.96}$ \\
Elastic Coding & \cellcolor{black!5}$\mathbf{89.21}$ & \cellcolor{black!5}$\mathbf{88.23}$ & \cellcolor{black!5}$\mathbf{86.37}$ & \cellcolor{black!5}$\mathbf{85.53}$ & \cellcolor{black!5}$\mathbf{82.78}$ & \cellcolor{black!5}$\mathbf{75.80}$ & $11.29$ & $4.46$ & $2.28$ \\
\midrule
\multicolumn{10}{l}{\textit{Clean-label centroid probe accuracy (diagnostic)}} \\
MCR$^2$ & $86.78$ & $81.63$ & $80.22$ & $78.03$ & $70.75$ & $67.33$ & $66.10$ & $76.66$ & $71.76$ \\
Fixed $\lambda=0.5$ & $81.18$ & $84.88$ & $77.41$ & $69.85$ & $62.91$ & $57.88$ & $54.50$ & $62.01$ & $71.58$ \\
Elastic Coding & \cellcolor{black!5}$\mathbf{89.24}$ & \cellcolor{black!5}$\mathbf{88.19}$ & \cellcolor{black!5}$\mathbf{86.40}$ & \cellcolor{black!5}$\mathbf{85.98}$ & \cellcolor{black!5}$\mathbf{83.49}$ & \cellcolor{black!5}$\mathbf{82.85}$ & \cellcolor{black!5}$\mathbf{82.99}$ & \cellcolor{black!5}$\mathbf{83.29}$ & \cellcolor{black!5}$\mathbf{85.59}$ \\
\bottomrule
\end{tabular*}
\end{table}

Elastic improves on fixed $\lambda=0.5$ in clean-centroid accuracy at all nine rates, and in observed-centroid accuracy at six of nine rates. At $50\%$ noise, Elastic versus fixed $0.5$ gives $82.78$ versus $58.96\%$ observed accuracy and $83.49$ versus $62.91\%$ clean-probe accuracy. Thus, replacing the adaptive procedure by constant $0.5$ does not reproduce its results under this protocol. This comparison addresses the specific constant-$0.5$ explanation; it does not establish superiority over fixed compression in general.

The gains depend on the noise regime. Between $10\%$ and $60\%$ noise, Elastic also exceeds ordinary MCR$^2$ in both readouts. At $50\%$ noise, its observed-label improvement over MCR$^2$ is $12.44$ percentage points; at $60\%$, it is $15.54$ points. In contrast, constant $0.5$ performs worse than MCR$^2$ in observed accuracy at $10\%$ and $30$--$60\%$ noise. Uniformly weakening compression therefore does not consistently improve classification in this comparison.

Appendix~\ref{app:adaptation-controls} provides all nine weight trajectories and the realised learning-rate controls. Elastic's first-epoch mean weights are $0.997$--$1.000$, whereas its final means are $0.483$--$0.542$: it retains nearly full compression initially and relaxes it later. The endpoint therefore does not describe the full trajectory. However, the common loss-based scheduler produces different realised learning rates across objectives, while all 27 displayed configurations reach epoch 100. The ablation compares complete procedures under a shared rule; it does not isolate feedback adaptation from its interaction with scheduling.

At $70$--$90\%$ noise, fixed $0.5$ has the highest observed-label accuracy, while Elastic retains the highest clean-probe accuracy. For example, at $80\%$, Elastic reaches $83.29\%$ with clean centroids but only $4.46\%$ with observed centroids. Since these readouts share the same features, the discrepancy concerns the labels used to construct the centroids, rather than a change in the encoder. This is consistent with the idealised span-2 threshold $\eta=2/3$, beyond which each incoming rival outweighs the matching class. It illustrates how semantic structure can survive while class-name alignment fails, without establishing a training threshold or making the clean probe a deployable classifier.

\subsection{Spectral competition and gradient conflict}
\label{sec:mechanism-controls}
The gap in Proposition~\ref{prop:subspace-competition-cn} does not generally predict activation of the conflict controller. The 36 fixed-feature configurations in Appendix~\ref{app:mechanism-controls} separate exact isotropy, finite-sample isotropy, anisotropy, and overlapping subspaces. Under exact orthogonal isotropy, concentrated noise at rate $0.7$ gives a negative gap of $-0.0667$ but zero tangent gradients and zero stabilised conflict. This supplies a direct example in which spectral competition does not trigger adjustment; departures from that geometry produce different gap--conflict relationships.

Six additional CIFAR-10 runs compare MCR$^2$ and Elastic under clean labels, $50\%$ dispersed flips, and $50\%$ one-rival cyclic flips. We track conflict and covariance-contribution gap proxies on a fixed diagnostic subset. At the matched noise rate, Elastic's final rank-1 proxy is $0.156$ for dispersed noise and approximately $-0.001$ for concentrated noise. Its clean-probe accuracies are $73.07\%$ and $86.64\%$, respectively, while observed accuracies are $72.78\%$ and $41.95\%$. Thus, a weaker class-name-aligned gap need not coincide with worse semantic representation quality: concentrated corruption can instead make the two readouts diverge.

Clean-label training also activates Elastic: its final-epoch mean conflict is $1.871$ and mean weight is $0.536$. Moreover, MCR$^2$ has lower final conflict under concentrated noise ($1.279$) than under clean labels ($1.369$), so conflict magnitude alone does not order noise severity. Appendix~\ref{app:mechanism-controls} reports the trajectories and all four proxy ranks; even the signs of the descriptive proxy--conflict correlations vary with method, noise structure, and rank. These proxies compare covariance contributions and are not the eigengap of a general nonorthogonal mixture. Together, the controls support an optimisation-conflict interpretation rather than a detector specific to label noise or negative spectral gaps. The earlier fixed-feature MNIST and low-noise checks in Appendix~\ref{app:theory-checks} complement this distinction: concentrated errors at low rates need not remove clean-direction dominance.

\subsection{Representation geometry}
\label{sec:training-geometry-cn}

\begin{figure}[!t]

\centering
\includegraphics[width=\linewidth]{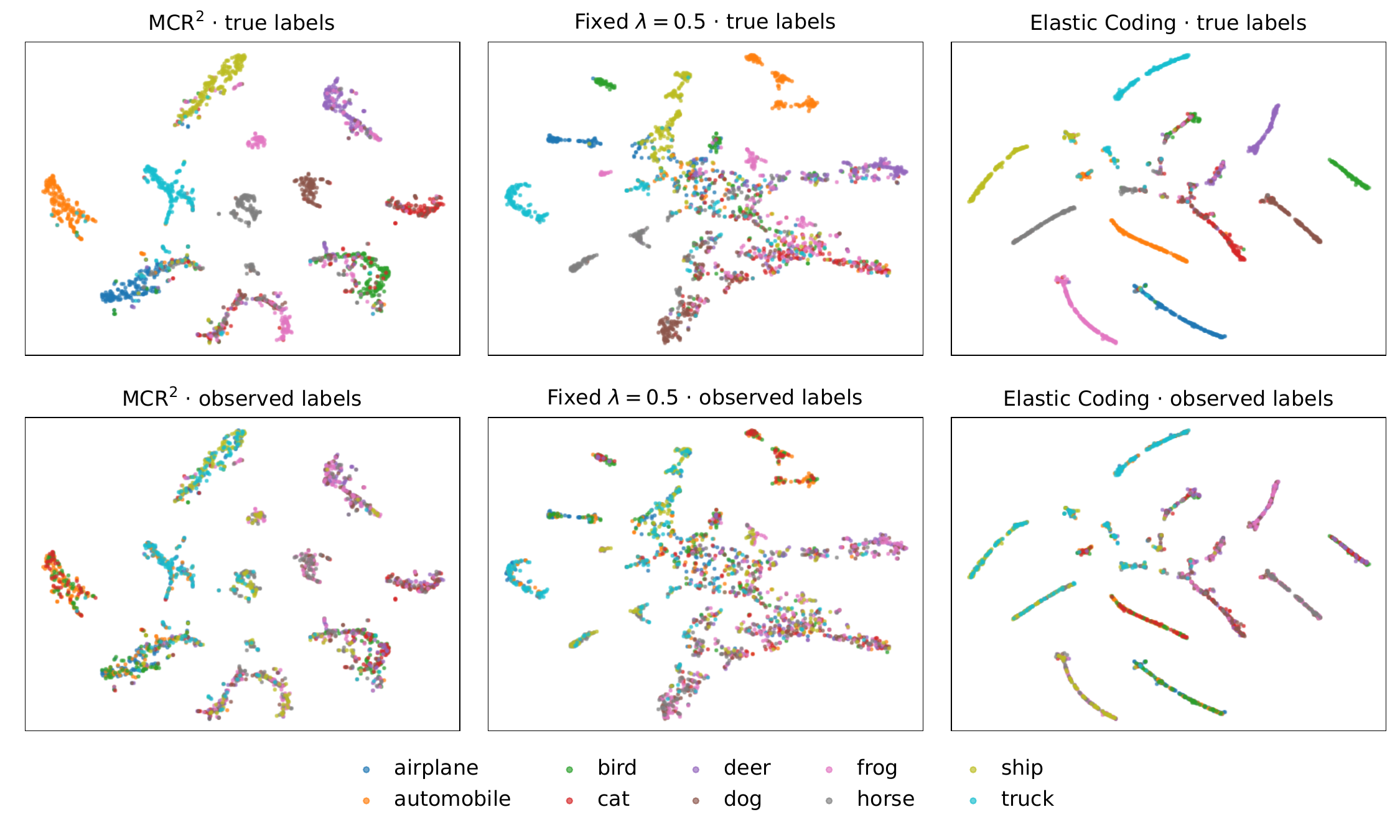}
\caption{CIFAR-10 training representations at $50\%$ span-$2$ label noise. Columns show MCR$^2$, fixed $\lambda=0.5$, and Elastic Coding; rows use true or observed labels. All methods use the same $2{,}000$ images, with identical coordinates across rows within each method.}
\label{fig:train-geometry-50-cn}

\end{figure}

Figure~\ref{fig:train-geometry-50-cn} compares MCR$^2$, fixed $\lambda=0.5$, and Elastic Coding at $50\%$ span-$2$ noise. Each method uses the same $2{,}000$ training images, and its identical t-SNE coordinates are coloured by true and observed labels. Recolouring the same points helps distinguish semantic grouping from agreement with corrupted labels. The methods use separate projections; distances between panels are not directly comparable. In the original $512$-dimensional space, a reference-centroid diagnostic recovers the true class of $72.52\%$, $63.08\%$, and $86.00\%$ of mislabeled training images for MCR$^2$, fixed $\lambda=0.5$, and Elastic Coding, respectively. The reference centroids use only correctly labelled training images, identified with synthetic ground truth. These results describe representation structure under the disclosed training protocol; this diagnostic is not an implementable classifier when clean labels are unavailable.

Appendix~\ref{app:representation-geometry} extends the visualisation to $80\%$ noise and checks geometry using all mislabeled training images, beyond the plotted subset. Elastic retains $86.70\%$ centroid recovery, compared with $78.86\%$ for MCR$^2$ and $63.39\%$ for fixed $0.5$. A complementary rank-10 subspace diagnostic finds that $93.01\%$ of Elastic's mislabeled examples have more energy in their true-class reference subspace than in their observed-class reference subspace. This is a two-subspace comparison, not ten-class accuracy. Its agreement with the centroid diagnostic supports semantic preservation in the original feature space, while the poor observed-label test accuracy at this rate shows that preserved geometry alone does not resolve class-name assignment.

\subsection{Broader evaluation with five random seeds}
\label{sec:broader-noise-evaluation-cn}
We compare MCR$^2$ and Elastic with CE, GCE~\citep{zhang2018generalizednoise}, SCE~\citep{wang2019symmetricnoise}, APL~\citep{ma2020normalizednoise}, AEL~\citep{zhou2021asymmetricnoise}, ANL~\citep{ye2024activenegative}, JAL~\citep{wang2025jointasymmetric}, and VBL~\citep{wang2026variationbounded}. CIFAR-20~\citep{krizhevsky2009tinyimages} and Imagenette~\citep{Howard_Imagenette_2019} use span-2 noise at $10\%$ and $20\%$. ANIMAL-10N~\citep{song2019selfie} uses its observed labels and $50{,}000/5{,}000$ training/test images. Clothing1M-100K is a fixed, class-stratified subset of $100{,}000$ images from a $64\times64$ derivative of Clothing1M~\citep{xiao2015clothing}, with $10{,}526$ test images; it is not the original full-million-image benchmark.

Each method--setting combination has five runs, seeds 42--46. Synthetic experiments pair model and corruption seeds; real-noise experiments vary training randomness while keeping observed labels and the Clothing subset fixed. We reuse the matching seed-42 runs and report means and sample standard deviations over all five, giving 300 results. Every Table~\ref{tab:broader-structured-results-cn} run has 100 full epochs. Adam uses weight decay $5\times10^{-4}$, initial rate $5\times10^{-4}$ for coding methods and $10^{-3}$ for classification losses, and cosine decay to $10^{-5}$ over 100 epochs (synthetic) or 80 epochs followed by a constant floor (real noise). Batch sizes are 1000 on CIFAR-20 and 400 otherwise.

\begin{table}[!htbp]
\centering
\footnotesize
\setlength{\tabcolsep}{1.5pt}
\caption{Standard test accuracy (\%, mean $\pm$ sample standard deviation over five seeds). Coding methods use observed-label centroids; classification losses use their trained classifiers. Bold denotes the largest mean in each column, not a significance test. The final row is Elastic minus the strongest baseline mean, in percentage points.}
\label{tab:broader-structured-results-cn}
\begin{tabular*}{\linewidth}{@{\extracolsep{\fill}}l*{6}{r}@{}}
	\toprule
	Method & \shortstack{CIFAR-20\\10\%} & \shortstack{CIFAR-20\\20\%} & \shortstack{Imagenette\\10\%} & \shortstack{Imagenette\\20\%} & \shortstack{ANIMAL\\-10N} & \shortstack{Clothing\\1M-100K} \\
	\midrule
	CE & $71.98$\,{\fontsize{6}{7}\selectfont$\pm0.30$} & $65.52$\,{\fontsize{6}{7}\selectfont$\pm0.39$} & \cellcolor{black!5}$\mathbf{79.46}$\,{\fontsize{6}{7}\selectfont$\mathbf{\pm0.22}$} & \cellcolor{black!5}$\mathbf{77.56}$\,{\fontsize{6}{7}\selectfont$\mathbf{\pm0.29}$} & $78.72$\,{\fontsize{6}{7}\selectfont$\pm0.30$} & $61.07$\,{\fontsize{6}{7}\selectfont$\pm0.21$} \\
	GCE & $61.42$\,{\fontsize{6}{7}\selectfont$\pm1.06$} & $59.50$\,{\fontsize{6}{7}\selectfont$\pm1.64$} & $76.01$\,{\fontsize{6}{7}\selectfont$\pm0.39$} & $74.41$\,{\fontsize{6}{7}\selectfont$\pm0.71$} & $76.14$\,{\fontsize{6}{7}\selectfont$\pm0.84$} & $47.87$\,{\fontsize{6}{7}\selectfont$\pm1.58$} \\
	SCE & $71.90$\,{\fontsize{6}{7}\selectfont$\pm0.43$} & $64.53$\,{\fontsize{6}{7}\selectfont$\pm0.84$} & $74.06$\,{\fontsize{6}{7}\selectfont$\pm0.67$} & $71.86$\,{\fontsize{6}{7}\selectfont$\pm0.72$} & $76.84$\,{\fontsize{6}{7}\selectfont$\pm0.85$} & $60.74$\,{\fontsize{6}{7}\selectfont$\pm0.39$} \\
	APL & $69.70$\,{\fontsize{6}{7}\selectfont$\pm0.22$} & $66.79$\,{\fontsize{6}{7}\selectfont$\pm1.13$} & $67.83$\,{\fontsize{6}{7}\selectfont$\pm0.86$} & $63.46$\,{\fontsize{6}{7}\selectfont$\pm4.80$} & $55.55$\,{\fontsize{6}{7}\selectfont$\pm1.60$} & $60.85$\,{\fontsize{6}{7}\selectfont$\pm0.48$} \\
	AEL & $17.02$\,{\fontsize{6}{7}\selectfont$\pm1.51$} & $12.22$\,{\fontsize{6}{7}\selectfont$\pm1.68$} & $44.28$\,{\fontsize{6}{7}\selectfont$\pm0.72$} & $37.23$\,{\fontsize{6}{7}\selectfont$\pm0.77$} & $41.41$\,{\fontsize{6}{7}\selectfont$\pm0.36$} & $12.96$\,{\fontsize{6}{7}\selectfont$\pm2.46$} \\
	ANL & $53.21$\,{\fontsize{6}{7}\selectfont$\pm2.46$} & $37.12$\,{\fontsize{6}{7}\selectfont$\pm5.18$} & $37.07$\,{\fontsize{6}{7}\selectfont$\pm1.24$} & $31.21$\,{\fontsize{6}{7}\selectfont$\pm5.83$} & $41.22$\,{\fontsize{6}{7}\selectfont$\pm0.23$} & $58.01$\,{\fontsize{6}{7}\selectfont$\pm0.62$} \\
	JAL & $53.40$\,{\fontsize{6}{7}\selectfont$\pm1.39$} & $49.39$\,{\fontsize{6}{7}\selectfont$\pm2.28$} & $68.96$\,{\fontsize{6}{7}\selectfont$\pm0.37$} & $63.79$\,{\fontsize{6}{7}\selectfont$\pm4.48$} & $61.70$\,{\fontsize{6}{7}\selectfont$\pm0.51$} & $58.11$\,{\fontsize{6}{7}\selectfont$\pm0.76$} \\
	VBL & $70.38$\,{\fontsize{6}{7}\selectfont$\pm0.17$} & $67.85$\,{\fontsize{6}{7}\selectfont$\pm0.59$} & $68.75$\,{\fontsize{6}{7}\selectfont$\pm0.82$} & $62.97$\,{\fontsize{6}{7}\selectfont$\pm6.65$} & $66.54$\,{\fontsize{6}{7}\selectfont$\pm0.58$} & $60.62$\,{\fontsize{6}{7}\selectfont$\pm0.08$} \\
	MCR$^2$ & $69.57$\,{\fontsize{6}{7}\selectfont$\pm0.39$} & $68.24$\,{\fontsize{6}{7}\selectfont$\pm0.68$} & $76.66$\,{\fontsize{6}{7}\selectfont$\pm0.77$} & $75.08$\,{\fontsize{6}{7}\selectfont$\pm0.30$} & $78.18$\,{\fontsize{6}{7}\selectfont$\pm0.37$} & $63.55$\,{\fontsize{6}{7}\selectfont$\pm0.86$} \\
	Elastic Coding & \cellcolor{black!5}$\mathbf{74.39}$\,{\fontsize{6}{7}\selectfont$\mathbf{\pm0.78}$} & \cellcolor{black!5}$\mathbf{71.03}$\,{\fontsize{6}{7}\selectfont$\mathbf{\pm0.74}$} & $79.26$\,{\fontsize{6}{7}\selectfont$\pm0.35$} & $76.56$\,{\fontsize{6}{7}\selectfont$\pm0.81$} & \cellcolor{black!5}$\mathbf{81.69}$\,{\fontsize{6}{7}\selectfont$\mathbf{\pm0.36}$} & \cellcolor{black!5}$\mathbf{65.33}$\,{\fontsize{6}{7}\selectfont$\mathbf{\pm0.76}$} \\
	\midrule
	$\Delta_{\mathrm{best}}$ & \textcolor{gainred}{$+2.41$} & \textcolor{gainred}{$+2.79$} & {\fontsize{6}{7}\selectfont\textcolor{gainblue}{$-0.20$}} & {\fontsize{6}{7}\selectfont\textcolor{gainblue}{$-1.00$}} & \textcolor{gainred}{$+2.97$} & \textcolor{gainred}{$+1.78$} \\
	\bottomrule
\end{tabular*}
\end{table}

For standard accuracy, coding methods use observed-label centroids and classification losses use their trained linear classifiers. The standard readout for each checkpoint uses a deterministic feature cache. Table~\ref{tab:broader-structured-results-cn} reports the five-seed standard-readout results; all standard-accuracy rankings and differences below refer to this table.

Elastic exceeds MCR$^2$ in standard mean accuracy in all six settings, by $4.82$, $2.79$, $2.60$, $1.48$, $3.51$, and $1.78$ percentage points in table-column order. It has the highest mean in four of six settings: both CIFAR-20 noise rates, ANIMAL-10N, and Clothing1M-100K, with margins of $2.41$, $2.79$, $2.97$, and $1.78$ points over the strongest baseline, respectively. CE leads on Imagenette at $10\%$ and $20\%$ noise, exceeding Elastic by $0.20$ and $1.00$ points. These are descriptive mean differences, not claims of statistical significance.

The real-noise results extend the comparison beyond the synthetic span-2 construction: Elastic improves over MCR$^2$ by $3.51$ points on ANIMAL-10N and $1.78$ points on Clothing1M-100K, using observed-label centroids. These gains therefore do not require clean training labels for the readout. Conversely, CE's leading means on Imagenette show that an improvement over MCR$^2$ need not imply the best classifier across methods. The two coding methods share the representation and readout design, whereas comparisons with classification losses also involve their learned classifier heads.

The five-seed summaries describe variation across the tested initialisations and, for synthetic noise, paired corruption draws. They do not separately estimate the effects of model and noise randomness. Appendix~\ref{app:reproducibility} further clarifies that real-noise labels and the Clothing subset remain fixed, and that terminal checkpoints are used without best-test-epoch selection. The observed mean gains therefore support consistency across this evaluation, without establishing robustness to alternative data subsets or hyperparameter choices.

Some losses remain weak under the common training configuration. On CIFAR-20 at $20\%$ noise, AEL reaches $12.22\pm1.68\%$ versus CE's $65.52\pm0.39\%$, so its low accuracy persists across the five runs. Appendix~\ref{app:baseline-audit} reports 24 loss/gradient checks against pinned reference implementations, with no discrepancy on the tested inputs. These checks address implementation agreement but do not establish optimal hyperparameters or reproduce each original paper's full training recipe; the cause of the weak results remains unresolved. We report these fixed configurations and observed outcomes without a score-driven retuning exercise. The broader evaluation shows a standard-accuracy advantage for Elastic in most evaluated settings, with the ranking depending on the dataset and noise setting.

\section{Conclusion}
\label{sec:conclusion}

MCR$^2$ can learn useful representations despite incorrect training labels, but the reasons for this robustness and its limits have remained unclear. We investigated these questions and showed, under a simplified representation model, why the distribution of label errors matters alongside their frequency: dispersed errors can leave the true class structure dominant, whereas concentrated errors can create a strong competing structure. Motivated by this analysis, we introduced Elastic Coding, which adjusts the strength of class compression when it opposes the label-independent objective of maintaining diverse features.
Across the evaluated datasets, Elastic Coding improves on MCR$^2$ and performs favourably against the compared baselines in most settings. Our experiments also highlight an important distinction: preserving meaningful representations does not necessarily recover the correct class names when supervision is severely corrupted. The broader contribution is to connect an explanation of robustness with a practical way to make learning more flexible under noisy supervision. Rather than identifying and correcting individual wrong labels, Elastic Coding adjusts how strongly the model follows their grouping. These findings offer a basis for developing interpretable learning objectives that preserve useful data structure while adapting to imperfect supervision. Establishing when this adjustment is most beneficial remains an important direction for future work.

\label{main:end}
\clearpage

\section*{AI Use Statement}
GPT-5.6 Sol and GPT-6 Astra were used to assist with language polishing, checking mathematical proofs, and writing experimental code. The authors reviewed these contributions and remain fully responsible for the accuracy of the proofs, code, experimental results, claims, citations, and final manuscript.

\bibliography{references}
\bibliographystyle{iclr2027_conference}

\appendix
\section{Detailed proofs of propositions and corollaries}
\label{app:proofs-cn}

\subsection{Proof of the single-sample coding-rate influence bound}
\label{app:proof-bounded-influence-cn}

We begin by bounding the change in coding rate caused by one feature.

\begin{proof}[Proof of Proposition~\ref{prop:bounded-influence-cn}]
Since $\mA\succeq\mI$, every eigenvalue of $\mA$ is at least $1$. Thus, $\mA$ is positive definite and invertible. First, using
$\log a-\log b=\log(a/b)$ and
$\det(\mA^{-1}\mB)=\det(\mB)/\det(\mA)$, we obtain
\begin{align*}
\delta\gR(\vz,\mA)
&=\frac12\log\frac{\det(\mA+\beta\vz\vz^\top)}{\det\mA} \\
&=\frac12\log\det\!\left[\mA^{-1}(\mA+\beta\vz\vz^\top)\right] \\
&=\frac12\log\det\!\left(\mI+\beta\mA^{-1}\vz\vz^\top\right).
\end{align*}
The second line holds because
$\det[\mA^{-1}(\mA+\beta\vz\vz^\top)]
=\det(\mA^{-1})\det(\mA+\beta\vz\vz^\top)$.
Next, use the matrix determinant lemma
$\det(\mI+\vu\vv^\top)=1+\vv^\top\vu$.
Setting $\vu=\beta\mA^{-1}\vz$ and $\vv=\vz$ gives
\begin{align*}
\det\!\left(\mI+\beta\mA^{-1}\vz\vz^\top\right)
=1+\beta\vz^\top\mA^{-1}\vz,
\end{align*}
which proves the equality in Eq.~(\ref{eq:bounded-influence-cn}).

Finally, let $\mA=\mU\operatorname{diag}(a_1,\ldots,a_d)\mU^\top$  be an eigendecomposition.
Since $a_\ell\geq1$, we have $0<a_\ell^{-1}\leq1$, hence
$\mathbf0\prec\mA^{-1}\preceq\mI$. Therefore,
$0\leq\vz^\top\mA^{-1}\vz\leq\vz^\top\vz
=\lVert\vz\rVert_2^2\leq1$.
As $\beta\geq0$, we further have
$1\leq1+\beta\vz^\top\mA^{-1}\vz\leq1+\beta$.
Monotonicity of $\log(x)$ on the positive reals then gives
$0\leq\delta\gR(\vz,\mA)\leq\frac12\log(1+\beta)$.
\end{proof}

\subsection{Proof of transition-spectrum decay under the second-order approximation}
\label{app:proof-transition-spectrum-cn}

We next derive how label transitions attenuate the fixed-feature rate-reduction signal.

\begin{proof}[Proof of Proposition~\ref{prop:transition-spectrum-cn}]
The proof has four steps.

\textbf{Step 1: Express posterior mixture weights through $T$.}
Balanced true classes imply $\Pr(y=k)=1/K$. By Bayes' rule,
\begin{align*}
q_{k\mid j}
&=\Pr(y=k\mid\widetilde y=j)\\
&=\frac{\Pr(\widetilde y=j\mid y=k)\Pr(y=k)}
        {\sum_{\ell=1}^{K}\Pr(\widetilde y=j\mid y=\ell)\Pr(y=\ell)}\\
&=\frac{T_{kj}/K}{K^{-1}\sum_{\ell=1}^{K}T_{\ell j}}
=T_{kj},
\end{align*}
The last step uses the fact that every column of $T$ sums to $1$. The observed classes are also balanced:
$\Pr(\widetilde y=j)=K^{-1}\sum_kT_{kj}=1/K$. Thus,
\begin{align*}
\widetilde{\bm\Sigma}_j
=\sum_{k=1}^{K}T_{kj}\bm\Sigma_k,
\qquad
\bm\Sigma
=\frac1K\sum_{k=1}^{K}\bm\Sigma_k
=\frac1K\sum_{j=1}^{K}\widetilde{\bm\Sigma}_j.
\end{align*}

\textbf{Step 2: Expand the log determinant.}
Let
$F_\gamma(\bm\Sigma)=\frac12\log\det(\mI+\gamma\bm\Sigma)$.
Using $\log\det\mB=\operatorname{tr}(\log\mB)$ and
$\log(\mI+\gamma\bm\Sigma)
=\gamma\bm\Sigma-\gamma^2\bm\Sigma^2/2+O(\gamma^3)$, we have
\begin{align*}
F_\gamma(\bm\Sigma)
=\frac\gamma2\operatorname{tr}(\bm\Sigma)
-\frac{\gamma^2}{4}\operatorname{tr}(\bm\Sigma^2)
+O(\gamma^3).
\end{align*}
At the population level, the noisy MCR$^2$ objective is
\begin{align*}
\Delta\gR_T
=F_\gamma(\bm\Sigma)
-\frac1K\sum_{j=1}^{K}F_\gamma(\widetilde{\bm\Sigma}_j).
\end{align*}
Because
$\bm\Sigma=K^{-1}\sum_j\widetilde{\bm\Sigma}_j$, the first-order terms cancel exactly, giving
\begin{align*}
\Delta\gR_T
=\frac{\gamma^2}{4}
\left[
\frac1K\sum_{j=1}^{K}
\operatorname{tr}(\widetilde{\bm\Sigma}_j^2)
-\operatorname{tr}(\bm\Sigma^2)
\right]+O(\gamma^3).
\end{align*}

\textbf{Step 3: Compute the two quadratic traces using subspace orthogonality.}
From $\bm\Sigma_k=\mP_k/r$, $\mP_k^2=\mP_k$,
$\operatorname{tr}(\mP_k)=r$, and $\mP_k\mP_\ell=\mathbf0$ for $k\neq\ell$,
we obtain
\begin{align*}
\operatorname{tr}(\bm\Sigma_k\bm\Sigma_\ell)
=\begin{cases}
1/r,&k=\ell,\\
0,&k\neq\ell.
\end{cases}
\end{align*}
Hence, for every observed class $j$,
\begin{align*}
\operatorname{tr}(\widetilde{\bm\Sigma}_j^2)
&=\operatorname{tr}\!\left[
\left(\sum_kT_{kj}\bm\Sigma_k\right)
\left(\sum_\ell T_{\ell j}\bm\Sigma_\ell\right)
\right]\\
&=\sum_{k,\ell}T_{kj}T_{\ell j}
\operatorname{tr}(\bm\Sigma_k\bm\Sigma_\ell)
=\frac1r\sum_kT_{kj}^2.
\end{align*}
Therefore,
\begin{align*}
\frac1K\sum_j\operatorname{tr}(\widetilde{\bm\Sigma}_j^2)
=\frac{\lVert T\rVert_F^2}{Kr}.
\end{align*}
Similarly,
\begin{align*}
\operatorname{tr}(\bm\Sigma^2)
&=\frac1{K^2}\sum_{k,\ell}
\operatorname{tr}(\bm\Sigma_k\bm\Sigma_\ell)
=\frac1{Kr}.
\end{align*}
Substituting into Step 2 yields
\begin{align*}
\Delta\gR_T
=\frac{\gamma^2}{4Kr}(\lVert T\rVert_F^2-1)
+O(\gamma^3).
\end{align*}

\textbf{Step 4: Rewrite the result as distance from the fully mixed matrix.}
Let $\mJ=K^{-1}\vone\vone^\top$. Because $T$ is doubly stochastic,
$\sum_{k,j}T_{kj}=K$, so
\begin{align*}
\lVert\mJ\rVert_F^2=1,
\qquad
\langle T,\mJ\rangle_F
=\frac1K\sum_{k,j}T_{kj}=1.
\end{align*}
Consequently,
\begin{align*}
\lVert T-\mJ\rVert_F^2
&=\lVert T\rVert_F^2+\lVert\mJ\rVert_F^2
-2\langle T,\mJ\rangle_F\\
&=\lVert T\rVert_F^2-1.
\end{align*}
Substitution gives Eq.~(\ref{eq:transition-spectrum-rate-cn}).
\end{proof}

\subsection{Proof of the critical point for symmetric noise}
\label{app:proof-symmetric-threshold-cn}

We now specialise the transition-spectrum result to uniformly chosen wrong labels.

\begin{proof}[Proof of Corollary~\ref{cor:symmetric-threshold-cn}]
Let $\mJ=K^{-1}\vone\vone^\top$,and denote
$c=1-K\eta/(K-1)$. First, rearrange the transition matrix:
\begin{align*}
T
&=(1-\eta)\mI+\frac{\eta}{K-1}
(\vone\vone^\top-\mI)\\
&=\left(1-\frac{K}{K-1}\eta\right)\mI
+\frac{\eta}{K-1}\vone\vone^\top.
\end{align*}
On the other hand,
$-c/K=\eta/(K-1)-1/K$, so
\begin{align*}
T-\mJ
&=c\mI+
\left(\frac{\eta}{K-1}-\frac1K\right)
\vone\vone^\top
=c(\mI-\mJ).
\end{align*}
The matrix $\mI-\mJ$ is an orthogonal projector of rank $K-1$, so
\begin{align*}
\lVert\mI-\mJ\rVert_F^2
=\operatorname{tr}[(\mI-\mJ)^2]
=\operatorname{tr}(\mI-\mJ)=K-1.
\end{align*}
Therefore,
\begin{align*}
\lVert T-\mJ\rVert_F^2
=c^2(K-1).
\end{align*}
Clean labels correspond to $\eta=0$ and have spectral energy $K-1$. Thus, relative to clean labels, the second-order signal in Proposition~\ref{prop:transition-spectrum-cn} is multiplied by
$c^2=(1-K\eta/(K-1))^2$. Setting $c=0$ gives
$\eta=(K-1)/K$. For $K=10$, the critical point is $0.9$ for MNIST.
\end{proof}

\subsection{Derivation of the coding-strain expression}
\label{app:derivation-coding-strain-cn}

We derive the additional class coding rate introduced by contaminating features.

For observed class $j$, hold $\widetilde m_j$ fixed and let $\mA_j=\mI_d+\alpha_j\mC_j\mC_j^\top$. Since $\widetilde{\mZ}_j=[\mC_j,\mN_j]$, the increase in its coding rate is
\begin{align*}
\delta\gR_c(\mN_j)
&=\frac12\log\det\!\left(\mI_d+\alpha_j\widetilde{\mZ}_j\widetilde{\mZ}_j^\top\right)
  -\frac12\log\det\mA_j\\
&=\frac12\log\frac{\det(\mA_j+\alpha_j\mN_j\mN_j^\top)}{\det\mA_j}\\
&=\frac12\log\det\!\left(\mI_d+\alpha_j\mA_j^{-1}\mN_j\mN_j^\top\right)\\
&=\frac12\log\det\!\left(\mI+\alpha_j\mN_j^\top\mA_j^{-1}\mN_j\right).
\end{align*}
The final step uses Sylvester's identity, $\det(\mI+\mU\mV)=\det(\mI+\mV\mU)$. Because $\mA_j$ is positive definite, its inverse and logarithmic determinant are well defined. The identity matrix in the last line has dimension equal to the number of columns of $\mN_j$.

\subsection{Proof of the observed-class subspace competition spectrum}
\label{app:proof-subspace-competition-cn}

We use the observed-class second moment to compare clean and off-class directions.

\begin{proof}[Proof of Proposition~\ref{prop:subspace-competition-cn}]
From Eq.~(\ref{eq:noisy-second-moment-general-cn}) and $\bm\Sigma_k=\mP_k/r$,
\begin{align*}
\widetilde{\bm\Sigma}_j
=\frac1r\sum_{k=1}^{K}q_{k\mid j}\mP_k.
\end{align*}
Take any $\vv\in\mathcal S_k=\operatorname{range}(\mP_k)$. We have $\mP_k\vv=\vv$, while orthogonality gives $\mP_\ell\vv=\mathbf0$ for $\ell\neq k$. Hence
\begin{align*}
\widetilde{\bm\Sigma}_j\vv
&=\frac1r\sum_{\ell=1}^{K}q_{\ell\mid j}\mP_\ell\vv
=\frac{q_{k\mid j}}r\vv.
\end{align*}
Thus, every vector in $\mathcal S_k$ is an eigenvector of $\widetilde{\bm\Sigma}_j$ with eigenvalue $q_{k\mid j}/r$. Because $\dim(\mathcal S_k)=r$, this eigenvalue has multiplicity $r$. Eigenvalues on the orthogonal complement of all semantic subspaces are zero.

Consequently, $\mI+\gamma\widetilde{\bm\Sigma}_j$ has eigenvalue $1+\gamma q_{k\mid j}/r$ on $\mathcal S_k$, with multiplicity $r$. Its determinant is the product of all eigenvalues, so
\begin{align*}
F_\gamma(\widetilde{\bm\Sigma}_j)
&=\frac12\log\det(\mI+\gamma\widetilde{\bm\Sigma}_j)\\
&=\frac12\sum_{k=1}^{K}
r\log\!\left(1+\frac{\gamma q_{k\mid j}}r\right).
\end{align*}
This proves Eq.~(\ref{eq:class-rate-spectrum-cn}).

The eigenvalue on the matching true-class subspace $\mathcal S_j$ is $q_{j\mid j}/r$, whereas the largest eigenvalue on an outside-class subspace is $\max_{k\neq j}q_{k\mid j}/r$. Their difference is $g_j$ in Eq.~(\ref{eq:clean-dominance-gap-cn}). Therefore, $\mathcal S_j$ is the unique leading $r$-dimensional eigensubspace exactly when $g_j>0$.
\end{proof}

\subsection{Proof of the clean-dominance threshold for span noise}
\label{app:proof-span-threshold-cn}

We apply the subspace comparison to cyclic span noise.

\begin{proof}[Proof of Corollary~\ref{cor:span-threshold-cn}]
Under cyclic span noise, each true class $k$ retains label $k$ with probability $1-\eta$ and changes to each of $k+1,\ldots,k+s$ (modulo $K$) with probability $\eta/s$. Cyclic shifts give every observed class the same incoming probability mass, so the transition matrix is doubly stochastic. By class balance and Step 1 of Appendix~\ref{app:proof-transition-spectrum-cn}, the posterior weights satisfy $q_{k\mid j}=T_{kj}$.

For any observed class $j$, the matching true class has posterior weight $q_{j\mid j}=1-\eta$. Exactly $s$ other true classes can transition to $j$, each with weight $\eta/s$. All remaining weights are zero. Thus
\begin{align*}
\max_{k\neq j}q_{k\mid j}=\frac\eta s.
\end{align*}
Substitution into Eq.~(\ref{eq:clean-dominance-gap-cn}) gives
\begin{align*}
g_j=g^{(s)}
=\frac1r\left(1-\eta-\frac\eta s\right).
\end{align*}
Finally, $g^{(s)}>0$ is equivalent to $1-\eta>\eta/s$, or $\eta<s/(s+1)$, equivalently $s>\eta/(1-\eta)$.
\end{proof}

\subsection{The boundary case of deterministic class permutation}
\label{app:proof-permutation-cn}

We also examine a boundary case in which every class name is permuted consistently. The clean-dominance gap compares directions by class name. Under such a permutation, however, the grouping of samples by true class does not change. Suppose every class is renamed by the same one-to-one permutation. This deterministic, globally consistent, reversible noise structure is uncommon in real data. We use it only as a theoretical boundary check.

\begin{cncorollary}[A deterministic class permutation preserves class partitions]
\label{cor:permutation-cn}
If $T=\mP$ is a permutation matrix, then
\begin{equation}
\left\lVert
\mP-\frac1K\vone\vone^\top
\right\rVert_F^2=K-1,
\end{equation}
exactly as with clean labels. A deterministic class permutation therefore renames entire classes without changing the sample partition.
\end{cncorollary}

This corollary shows why the nominal mislabeling rate alone cannot determine whether class partitions are damaged. Even if every class name is permuted, MCR$^2$ sees the same sample groups, with only their names changed.

\begin{proof}[Proof of Corollary~\ref{cor:permutation-cn}]
Let $\mJ=K^{-1}\vone\vone^\top$. A permutation matrix satisfies $\mP^\top\mP=\mI$ and $\mP\vone=\vone$, so
\begin{align*}
\lVert\mP\rVert_F^2
&=\operatorname{tr}(\mP^\top\mP)=K,\\
\lVert\mJ\rVert_F^2&=1,\\
\langle\mP,\mJ\rangle_F
&=\operatorname{tr}(\mP^\top\mJ)
=\frac1K\vone^\top\mP^\top\vone=1.
\end{align*}
Hence
\begin{align*}
\lVert\mP-\mJ\rVert_F^2
=K+1-2=K-1.
\end{align*}
The clean-label transition matrix is $\mI$, which also satisfies $\lVert\mI-\mJ\rVert_F^2=K-1$. Thus, both have the same second-order class signal in Proposition~\ref{prop:transition-spectrum-cn}. More directly, $T=\mP$ merely renames each true class: the collection of class-conditional second moments is permuted, and the class-conditional coding rate sums over classes, so the objective itself is unchanged.
\end{proof}

As a related synthetic-noise control, pair-flip keeps the original label of each true class $k$ with probability $1-\eta$ and changes it to a designated unique target class $P(k)$ with probability $\eta$. Its transition matrix is $T_\eta=(1-\eta)\mI+\eta\mP$. Only at $\eta=1$ does it become a deterministic class permutation. At $80\%$ pair-flip noise with $d=128$, clean-centroid probe accuracy remains about $98.2\%$. If centroids are instead built from noisy training labels and evaluated against original clean test labels, accuracy is only about $0.57\%$. Thus, the representation can preserve true digit structure even when class names have nearly followed a fixed permutation. This control illustrates why nominal noise rate does not describe noise structure. It does not suggest that deterministic permutations are a common real-world noise model.

\subsection{Proof of control of the opposing compression component under elastic adjustment}
\label{app:proof-elastic-control-cn}

Finally, we show how the adaptive weight limits the opposing compression component under the simplified rule.

\begin{proof}[Proof of Proposition~\ref{prop:elastic-control-cn}]
Ignoring the moving-average lag means $\bar\kappa_t^{\mathrm{opp}}=\kappa_t^{\mathrm{opp}}$. For brevity, let
\begin{align*}
E=\lVert\mG_E^{\mathrm{tan}}\rVert_F,
\qquad
A=\lVert\va_t\rVert_2.
\end{align*}
By Eq.~(\ref{eq:compression-dominance-cn}), $\kappa_t^{\mathrm{opp}}=A/(E+\delta)$. When $\lambda_{\min}=0$, Eq.~(\ref{eq:elastic-coefficient-cn}) becomes
\begin{align*}
\lambda_t=\min\!\left\{\frac{\tau}{\kappa_t^{\mathrm{opp}}},1\right\},
\end{align*}
where the continuous limit gives $\lambda_t=1$ if $\kappa_t^{\mathrm{opp}}=0$. Consider two cases.

If $\kappa_t^{\mathrm{opp}}\leq\tau$, then $\tau/\kappa_t^{\mathrm{opp}}\geq1$ and $\lambda_t=1$. Since $A=\kappa_t^{\mathrm{opp}}(E+\delta)$,
\begin{align*}
\lambda_t A=A
=\kappa_t^{\mathrm{opp}}(E+\delta)
\leq\tau(E+\delta)
=\tau E+\tau\delta.
\end{align*}
If $\kappa_t^{\mathrm{opp}}>\tau$, then $\tau/\kappa_t^{\mathrm{opp}}<1$ and $\lambda_t=\tau/\kappa_t^{\mathrm{opp}}$. Hence
\begin{align*}
\lambda_t A
=\frac{\tau}{\kappa_t^{\mathrm{opp}}}A
=\frac{\tau}{A/(E+\delta)}A
=\tau(E+\delta)
=\tau E+\tau\delta.
\end{align*}
Both cases satisfy Eq.~(\ref{eq:gradient-bound-cn}), completing the proof.
\end{proof}
\section{Empirical checks of the theory}
\label{app:theory-checks}

\subsection{Sample-wise normalisation under random label noise}
\label{sec:normalization-experiment-cn}

We first check how sample-wise normalisation affects robustness under random label noise. We compare standard MCR$^2$ with MCR$^2$ without sample-wise normalisation on MNIST. Both use the same encoder: two $3\times3$ convolutional layers with 32 and 64 output channels, each followed by ReLU, a $2\times2$ max-pooling layer, and fully connected layers of widths 1024 and 128. The network has no dropout. Standard MCR$^2$ normalises each 128-dimensional output to unit length. The ablation uses the raw output.

At each noise rate $\eta\in\{0.1,0.3,0.5,0.7,0.9\}$, we randomly select exactly an $\eta$ fraction of the training examples and replace each selected label uniformly with one of the other nine classes. Thus, every selected label is changed. Both methods share the same network initialisation, data order, and corrupted-label realisation. We train for 30 epochs with batch size 1000, SGD learning rate $10^{-3}$, weight decay $5\times10^{-4}$, model seed 42, and noise seed 10. We evaluate each frozen encoder using the clean-centroid probe of Section~\ref{sec:evaluation-protocol-cn}.

\begin{table}[t]
\caption{MNIST clean-centroid probe accuracy (\%) under uniform label noise after 30 epochs.}
\label{tab:mnist-normalization-noise-cn}
\centering
\small
\begin{tabular}{ccc}
\toprule
Noise $\eta$ & \multicolumn{2}{c}{Clean-centroid probe accuracy (\%)} \\
& MCR$^2$ & Without normalisation \\
\midrule
$0.1$ & \cellcolor{black!5}$\mathbf{98.40}$ & $32.23$ \\
$0.3$ & \cellcolor{black!5}$\mathbf{98.46}$ & $33.35$ \\
$0.5$ & \cellcolor{black!5}$\mathbf{98.08}$ & $44.40$ \\
$0.7$ & \cellcolor{black!5}$\mathbf{96.62}$ & $26.45$ \\
$0.9$ & \cellcolor{black!5}$\mathbf{77.38}$ & $48.37$ \\
\bottomrule
\end{tabular}
\end{table}

Standard MCR$^2$ retains high clean-centroid probe accuracy through $70\%$ corruption and declines near $90\%$. Without sample-wise normalisation, accuracy is much lower at every tested rate. This is consistent with Proposition~\ref{prop:bounded-influence-cn}: unit-length features give a uniform bound on each example's coding-rate contribution. Because removing normalisation also changes feature scale and optimisation, the accuracy gap alone does not isolate a label-noise-specific mechanism. The decline near $\eta=0.9$ is also consistent with Corollary~\ref{cor:symmetric-threshold-cn}, which predicts that the second-order class signal vanishes when the observed label becomes independent of the true class.

\subsection{Direct check of the random-label signal}
\label{sec:random-label-signal-experiment-cn}

We next test the predicted decline in the class signal under random label corruption. Corollary~\ref{cor:symmetric-threshold-cn} makes this prediction for fixed features, so we do not retrain the encoder. We freeze a clean-label MCR$^2$ model with $d=128$ and select 5,421 MNIST training examples per class, yielding a balanced set of 54,210 examples. At each noise rate, we randomly relabel the specified fraction within every true class, choosing each wrong label uniformly from the other nine classes.

\begin{figure}[t]
\centering
\includegraphics[width=0.68\linewidth]{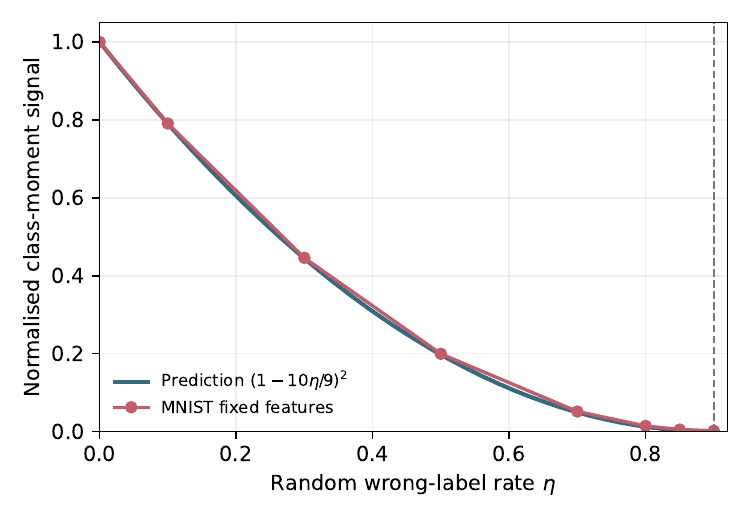}
\caption{Predicted and measured fixed-feature class signal under random label noise on balanced MNIST.}
\label{fig:mnist-random-label-signal-cn}
\end{figure}

Let $\widehat{\bm\Sigma}$ be the second moment of all fixed features, and let $\widehat{\bm\Sigma}^{\mathrm{true}}_k$ and $\widehat{\bm\Sigma}^{\mathrm{obs}}_j(\eta)$ be the moments grouped by true and observed labels. We measure the class-moment signal relative to clean labels:
\[
S(\eta)=
\frac{\frac1K\sum_{j=1}^{K}
\lVert\widehat{\bm\Sigma}^{\mathrm{obs}}_j(\eta)-\widehat{\bm\Sigma}\rVert_F^2}
{\frac1K\sum_{k=1}^{K}
\lVert\widehat{\bm\Sigma}^{\mathrm{true}}_k-\widehat{\bm\Sigma}\rVert_F^2}.
\]
For $K=10$, the predicted population scaling is $S(\eta)=(1-10\eta/9)^2$. Figure~\ref{fig:mnist-random-label-signal-cn} compares this curve with the measured signal.

The measured signal closely follows the predicted decline. At $\eta=0.5$, the predicted and measured ratios are $0.1975$ and $0.1996$. At $\eta=0.9$, they are $0$ and $0.0022$. This diagnostic directly examines label-induced mixing of fixed feature moments. It does not measure the exact log-determinant rate reduction or the outcome of noisy-label training.

\subsection{Structured noise and subspace competition}
\label{sec:structured-experiment-cn}

We then examine how the concentration of label errors changes the leading class direction. To test Proposition~\ref{prop:subspace-competition-cn} and Corollary~\ref{cor:span-threshold-cn}, we fix $\eta=0.8$ on MNIST and vary the span of cyclic noise. The corollary predicts a zero clean-dominance gap at $s=4$ and a positive gap when $s>4$.

We freeze the clean-label MNIST encoder with $d=128$ used above and take a balanced subset of 5,421 training examples per class. For each true class $k$, the top $r=4$ eigenvectors of its clean second moment define a reference subspace with orthonormal basis $\mU_k$. The mean pairwise overlap between these ten subspaces is below $10^{-5}$. We then change $80\%$ of labels within each true class using cyclic noise with span $s\in\{2,3,4,5,9\}$, keeping the features fixed.

\begin{figure}[t]
\centering
\includegraphics[width=\linewidth]{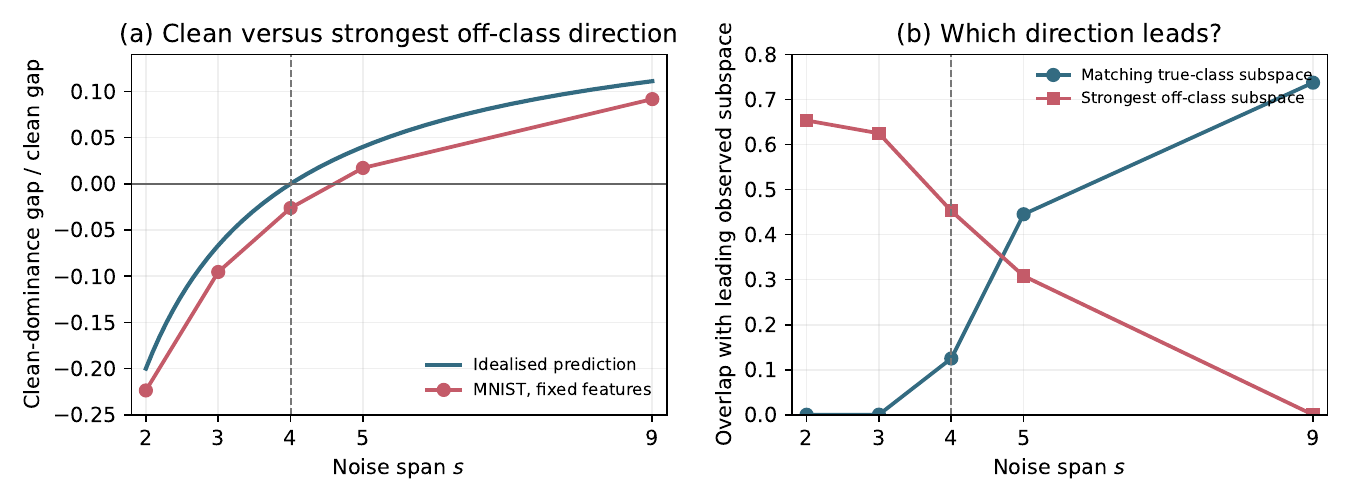}
\caption{Fixed-feature MNIST subspace competition at $80\%$ cyclic label noise. Left: normalised clean-dominance gap. Right: overlap with matching and strongest off-class subspaces.}
\label{fig:mnist-subspace-competition-cn}
\end{figure}

For observed class $j$, let $\widehat{\bm\Sigma}^{\mathrm{obs}}_j$ be its feature second moment. We compare the energy along the matching true-class subspace with the strongest off-class competitor:
\[
\widehat g_j=\frac1r\operatorname{tr}(\mU_j^\top\widehat{\bm\Sigma}^{\mathrm{obs}}_j\mU_j)
-\max_{k\ne j}\frac1r\operatorname{tr}(\mU_k^\top\widehat{\bm\Sigma}^{\mathrm{obs}}_j\mU_k).
\]
We average $\widehat g_j$ over the ten observed classes and divide by the corresponding mean gap with clean labels. Under the idealised model, the comparable prediction is $r g^{(s)}=1-\eta-\eta/s=0.2-0.8/s$. Figure~\ref{fig:mnist-subspace-competition-cn} also compares the leading four-dimensional eigenspace of each observed-class moment with the matching and strongest off-class reference subspaces.

\begin{table}[t]
\caption{Fixed-feature MNIST clean-dominance gap under $80\%$ cyclic label noise. The empirical gap is normalised by its clean-label value.}
\label{tab:span-gap-cn}
\centering
\begin{tabular}{lccccc}
\toprule
Noise span $s$ & $2$ & $3$ & $4$ & $5$ & $9$ \\
\midrule
Idealised $r g^{(s)}$ & $-0.200$ & $-0.067$ & $0$ & $0.040$ & $0.111$ \\
Empirical mean gap / clean gap & $-0.224$ & $-0.095$ & $-0.026$ & $0.017$ & $0.092$ \\
Classes with positive empirical gap & $0/10$ & $0/10$ & $1/10$ & $8/10$ & $10/10$ \\
\bottomrule
\end{tabular}
\end{table}

The measured mean gap changes from $-0.224$ at $s=2$ and $-0.095$ at $s=3$ to $0.017$ at $s=5$ and $0.092$ at $s=9$, with a near-zero value at $s=4$. The matching subspace has a positive gap in $0$, $8$, and $10$ of the ten observed classes at $s=2$, $s=5$, and $s=9$, respectively. At $s=2$, the leading observed-class eigenspace aligns mainly with an off-class subspace. By $s=9$, it aligns mainly with the matching one. This supports the predicted change in which class direction dominates as errors become more dispersed. The real MNIST class moments are not isotropic rank-four matrices, so the experiment checks the qualitative transition rather than the exact eigenvalues or threshold in Proposition~\ref{prop:subspace-competition-cn}.

\subsection{Control experiment with a small cyclic label-flip rate}
\label{sec:low-rate-cyclic-cifar10-cn}

Finally, we check whether concentrating a small number of errors in one wrong class necessarily undermines MCR$^2$ robustness. For each true CIFAR-10 class, we select exactly $500$ training images ($10\%$ of the class) and cyclically change their labels to the next class, wrapping the last class to the first. For the random-flip control, we give the same selected images labels drawn uniformly from the other nine classes. Clean-label training provides a baseline. All three runs use ResNet-18, $d=512$, batch size $1000$, the same model seed, and $100$ epochs. We evaluate by the clean-centroid probe of Section~\ref{sec:evaluation-protocol-cn}.

These retained runs use model/noise seed 42, $\epsilon^2=d/(3\sqrt{10})$, and Adam with initial learning rate $10^{-3}$ and weight decay $5\times10^{-4}$, with the plateau scheduling/stopping settings in Appendix~\ref{app:adaptation-controls}. Training uses random $32\times32$ crops with padding 8 and horizontal flips. The original probe also applies these augmentations when extracting training features to form centroids; test images use tensor conversion only, with evaluation batch size 512. Thus, the $88.13\%$ clean baseline in Table~\ref{tab:low-rate-cyclic-cifar10-cn} and the $88.26\%$ clean baseline in Table~\ref{tab:mechanism-summary} come from separate trained checkpoints and different readout pipelines. The latter uses deterministic, unaugmented training and test features. Their $0.13$-point difference does not isolate the effect of preprocessing.

\begin{table}[t]
\caption{CIFAR-10 clean-centroid probe accuracy (\%) under $10\%$ label flips. Cyclic and random flips use the same images and seed $42$.}
\label{tab:low-rate-cyclic-cifar10-cn}
\centering
\begin{tabular}{lc}
\toprule
Training labels & Clean-centroid probe accuracy (\%) \\
\midrule
Clean labels & \cellcolor{black!5}$\mathbf{88.13}$ \\
$10\%$ cyclic flips to the next class & $87.21$ \\
$10\%$ random flips to another class & $84.61$ \\
\bottomrule
\end{tabular}
\end{table}

Table~\ref{tab:low-rate-cyclic-cifar10-cn} shows that cyclic flipping is only $0.92$ percentage points below the clean baseline and $2.60$ points above random flipping at the same rate. It does not produce the anticipated pronounced failure. In the idealized model of Corollary~\ref{cor:span-threshold-cn}, each observed class contains $90\%$ from its matching true class and $10\%$ from the preceding class, giving $rg^{(1)}=0.8>0$. This experiment examines the low-noise side of the condition and shows that concentrated errors alone need not remove clean-direction dominance. The idealized spectral gap does not guarantee final accuracy ordering across noise structures in nonconvex training.
\section{Additional representation geometry}
\label{app:representation-geometry}

\begin{figure}[t]

\centering
\includegraphics[width=\linewidth]{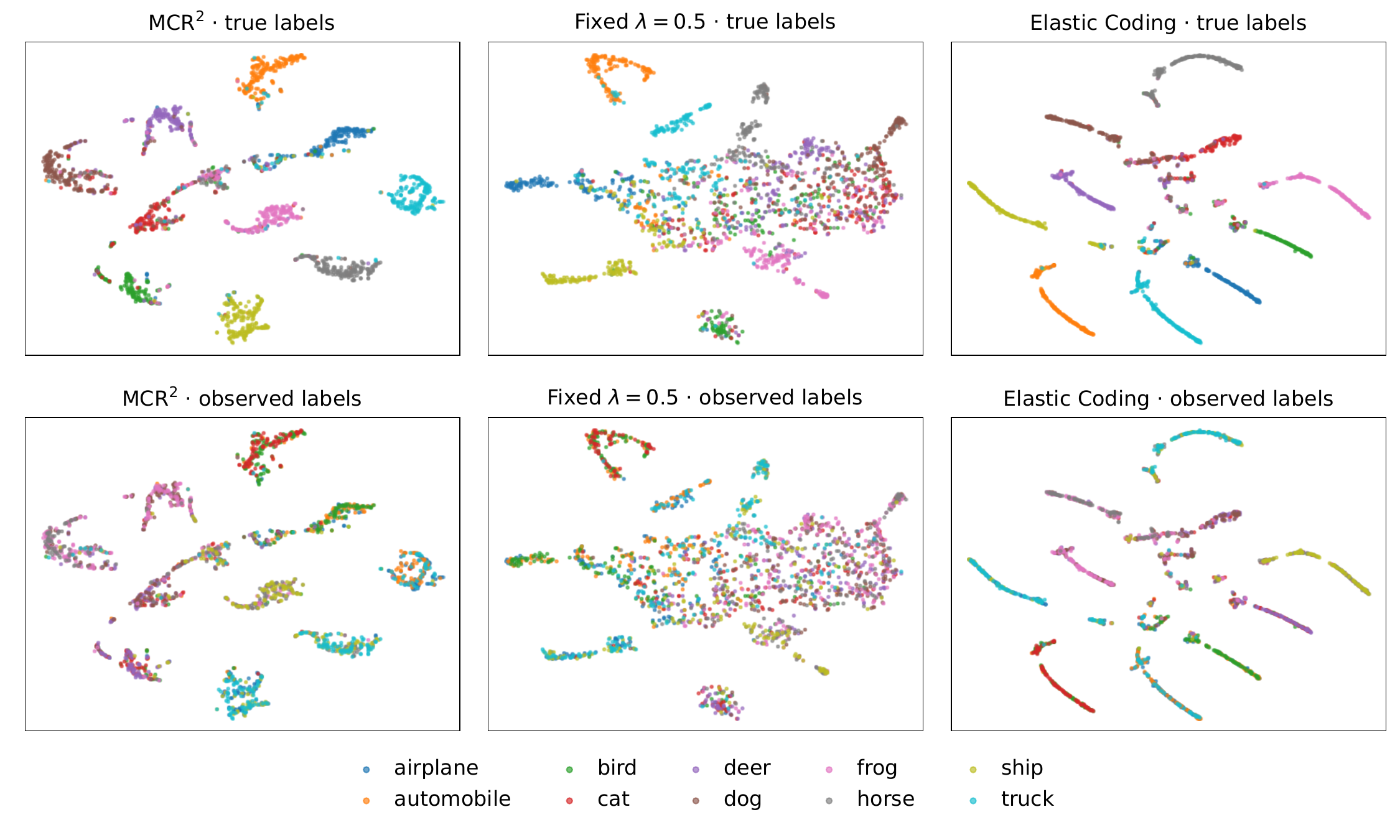}
\caption{CIFAR-10 training representations at $80\%$ span-$2$ label noise. Columns show MCR$^2$, fixed $\lambda=0.5$, and Elastic Coding; rows use true or observed labels. All methods use the same $2{,}000$ images, with identical coordinates across rows within each method.}
\label{fig:train-geometry-80-cn}

\end{figure}

We inspect the final training features at $50\%$ and $80\%$ span-$2$ noise for MCR$^2$, fixed $\lambda=0.5$, and Elastic Coding, using the existing seed-42 checkpoints and deterministic evaluation features without additional training. Figures~\ref{fig:train-geometry-50-cn} and~\ref{fig:train-geometry-80-cn} use the same class-balanced subset of $2{,}000$ CIFAR-10 training images (200 per true class). Within each method, identical t-SNE coordinates are coloured by true or observed labels. The original MCR$^2$ and Elastic projections are retained. The fixed-weight projections use the same settings: PCA to 50 dimensions followed by t-SNE with perplexity 30, PCA initialisation, automatic learning rate, Euclidean distance, 1,000 iterations, and random seed 42. Methods use separate projections, so distances between panels are not directly comparable.

To quantify structure in the original $512$-dimensional space, we use unit-normalised features and form a reference centroid for each true class from correctly labelled training images, then normalise each centroid. We assign each mislabeled training image to the centroid with the greatest cosine similarity and report the fraction assigned to its true class. At $50\%$ noise, all $25{,}000$ mislabeled images are evaluated using the remaining $25{,}000$ as references; at $80\%$, these counts are $40{,}000$ and $10{,}000$. The metric therefore uses the full training set, not only the plotted subset. It requires synthetic ground truth to identify correct labels and is not a deployable noisy-label classifier.

As a complementary diagnostic, we fit an uncentred rank-10 reference subspace to each class's correctly labelled features using truncated SVD. We report the fraction of mislabeled images whose squared projection norm onto the true-class subspace exceeds that onto the observed-class subspace. This compares two subspaces for each image and is not ten-class classification accuracy. The SVD uses seven power iterations and seed 42, matching the original analysis.

\begin{table}[htbp]

\centering
\small
\caption{Diagnostics on mislabeled training images in the original $512$-dimensional feature space (\%). Reference centroids and rank-10 subspaces use correctly labelled training examples, identified with synthetic ground truth.}
\label{tab:training-geometry-metrics}
\setlength{\tabcolsep}{5pt}
\begin{tabular}{llrr}
\toprule
Noise & Method & Centroid recovery & Subspace preference \\
\midrule
50\% & MCR$^2$ & 72.52 & 85.63 \\
50\% & Fixed $\lambda=0.5$ & 63.08 & 87.23 \\
50\% & Elastic Coding & \cellcolor{black!5}86.00 & \cellcolor{black!5}93.05 \\
\midrule
80\% & MCR$^2$ & 78.86 & 86.53 \\
80\% & Fixed $\lambda=0.5$ & 63.39 & 88.03 \\
80\% & Elastic Coding & \cellcolor{black!5}86.70 & \cellcolor{black!5}93.01 \\
\bottomrule
\end{tabular}
\par

\end{table}

Table~\ref{tab:training-geometry-metrics} reports both diagnostics for all three methods. At $80\%$ noise, true-class centroid recovery is $78.86\%$ for MCR$^2$, $63.39\%$ for fixed $\lambda=0.5$, and $86.70\%$ for Elastic Coding. The original MCR$^2$ and Elastic results are reused, and the fixed-weight results are computed from their saved deterministic feature caches. Each configuration uses one trained model; there are no additional seeds or confirmation runs. These descriptive diagnostics support the comparison under the disclosed training protocol. Observed-label test accuracy remains poor for all three methods at $80\%$ noise (Table~\ref{tab:conflict-elastic-cifar10-cn}); preserving true-class structure does not by itself recover the mapping from clusters to class names using noisy labels.

\section{Additional method details}
\label{app:additional-method-details}

\subsection{Directional coding strain}
We first separate the contribution of a contaminating feature along an existing class direction from its contribution along a new direction.

Let $\mC_j\mC_j^\top=\sum_{\ell=1}^{r_j}\rho_{j\ell}\vu_{j\ell}\vu_{j\ell}^\top$ with positive eigenvalues $\rho_{j\ell}$. The inverse in Eq.~(\ref{eq:group-strain-cn}) has weight $1/(1+\alpha_j\rho_{j\ell})$ along $\vu_{j\ell}$ and weight one on the orthogonal complement. Writing one contaminating feature as $\vn=\sum_{\ell=1}^{r_j}a_\ell\vu_{j\ell}+\vn_\perp$ gives
\begin{equation}
\delta\gR_c(\vn)=\frac12\log\!\left[1+\alpha_j\left(\sum_{\ell=1}^{r_j}\frac{a_\ell^2}{1+\alpha_j\rho_{j\ell}}+\lVert\vn_\perp\rVert_2^2\right)\right].
\label{eq:single-strain-decomposition-cn}
\end{equation}
An already populated direction contributes less to the marginal class rate than a new orthogonal direction. The group expression in Eq.~(\ref{eq:group-strain-cn}) also accounts for correlations among several contaminating features.

\subsection{Gradients on the unit sphere}
We next give the gradients used to compare expansion and compression after sample-wise normalisation.

The matrix identity $\mathrm d\log\det\mA=\operatorname{tr}(\mA^{-1}\mathrm d\mA)$ gives $\partial\gR/\partial\mZ=\alpha\mG^{-1}\mZ$. For an example in observed class $j$, the product of the class-rate weight and its inner coefficient is $(\widetilde m_j/m)\alpha_j=\alpha$. Hence $\partial\gR_c/\partial\vz_i=\alpha\mC_j^{-1}\vz_i$, which yields Eq.~(\ref{eq:mcr-gradient-cn}). The normalisation map has Jacobian $(\mI-\vz_i\vz_i^\top)/\lVert\vh_i\rVert_2$. Applying the chain rule yields Eq.~(\ref{eq:tangent-gradient-cn}).
For a matrix $\mH=[\vg_1,\ldots,\vg_m]$, let $\mathcal P_{\mZ}(\mH)$ apply $(\mI-\vz_i\vz_i^\top)$ to column $i$. The two ascent directions used by Elastic Coding are $\mG_E^{\mathrm{tan}}=\mathcal P_{\mZ}(\partial\gR/\partial\mZ)$ and $\mG_C^{\mathrm{tan}}=-\mathcal P_{\mZ}(\partial\gR_c/\partial\mZ)$. Their columns define the vectors in Eqs.~(\ref{eq:direction-cosine-cn})--(\ref{eq:opposing-component-cn}). The smoothed conflict ratio obeys $\bar\kappa_t^{\mathrm{opp}}=\beta\bar\kappa_{t-1}^{\mathrm{opp}}+(1-\beta)\kappa_t^{\mathrm{opp}}$. The weight is treated as constant during the encoder update.

\subsection{Class-adaptive extension}
We finally describe how the same weighting rule can be applied separately to each observed class.

For observed class $j$, let $\mathcal I_j$ index its minibatch examples, $\va_{j,t}=(a_{i,t})_{i\in\mathcal I_j}$, and $\mG_{E,j}^{\mathrm{tan}}$ contain the corresponding expansion-gradient columns. A class-specific version is
\begin{equation}
\kappa_{j,t}^{\mathrm{opp}}=\frac{\lVert\va_{j,t}\rVert_2}{\lVert\mG_{E,j}^{\mathrm{tan}}\rVert_F+\delta},\qquad
\lambda_{j,t}=\operatorname{clip}\!\left(\frac{\tau}{\bar\kappa_{j,t}^{\mathrm{opp}}},\lambda_{\min},1\right).
\label{eq:classwise-lambda-cn}
\end{equation}
It maximises $\gR(\mZ)-\sum_{j=1}^K\lambda_{j,t}(\widetilde m_j/2m)\log\det(\mI_d+\alpha_j\widetilde{\mZ}_j\widetilde{\mZ}_j^\top)$. This extension can relax compression differently across observed classes. The experiments in the main text use the global weight in Eq.~(\ref{eq:elastic-coefficient-cn}).

\section{Reproducibility and baseline implementation}
\label{app:reproducibility}

\subsection{Architecture, coding precision, and controller settings}
The Table~\ref{tab:conflict-elastic-cifar10-cn} and Table~\ref{tab:broader-structured-results-cn} experiments use a CIFAR-style ResNet-18: a $3\times3$ initial convolution, no initial max-pooling, and global average pooling. The projection is Linear$(512,512)$ without bias, BatchNorm, ReLU, and Linear$(512,d)$, followed by per-sample $\ell_2$ normalisation, with $d=512$. Classification losses attach a learned Linear$(d,K)$ head to the same normalised representation. There is no dropout in the encoder, projection, or head, and no pretrained encoder initialisation.

For these learned-representation experiments and the new mechanism controls, we set
\begin{equation}
\epsilon^2=\frac{d}{3\sqrt K},\qquad
\alpha=\frac{d}{m\epsilon^2}=\frac{3\sqrt K}{m}.
\label{eq:experimental-epsilon}
\end{equation}
Here $d$ is the representation dimension and $K$ the number of classes; the rule specifies \emph{squared} precision, not $\epsilon$. The values for $d=512$ are approximately $53.9695$, $45.6126$, and $38.1622$ for $K=10,14,20$. The resulting $\gamma=3\sqrt K$ is not the small-$\gamma$ asymptotic regime of Proposition~\ref{prop:transition-spectrum-cn}. That expansion is a fixed-feature analytical result, not a quantitative approximation guaranteed for these training settings.

Elastic uses $\tau=1$, EMA coefficient $\beta=0.9$, compression floor $\lambda_{\min}=0.05$, and $\delta=10^{-12}$ in the tangent-gradient cosine and norm-ratio denominators. The EMA starts at the first observed ratio. The reciprocal uses $\max(\bar\kappa_t^{\mathrm{opp}},10^{-12})$, and the resulting weight is clipped to $[0.05,1]$ and detached before the encoder update. These settings are identical across datasets and noise rates. Clean labels do not enter the loss, controller, or loss-based learning-rate/stopping rules. The settings were retained from the pre-existing experiment configurations; the available records do not establish their original selection procedure. Consequently, we do not claim an independently validated, clean-label-free hyperparameter search or optimality of these constants.

\subsection{Data, seeds, and readouts}
Only the Table~\ref{tab:broader-structured-results-cn} study uses five repetitions. For synthetic noise the model/corruption seed pairs are $(42,42),\ldots,(46,46)$; this is five paired trials, not a factorial design separating the two sources of variance. Exactly $\operatorname{round}(N\eta)$ training indices are selected without replacement, and every selected label is changed by span-2 corruption. The CIFAR-100 fine-to-coarse mapping was checked against the supplied 20-class labels. Dataset files and splits were matched across machines before training.

For ANIMAL-10N and Clothing1M-100K, observed labels are fixed and only model/training randomness varies. ANIMAL-10N uses an Activeloop mirror with $50{,}000$ training and $5{,}000$ test images. Clothing1M-100K uses the same $64\times64$ Kaggle derivative and stratified $100{,}000$-image sample chosen with seed 42 in every run; its $10{,}526$-image test set is unchanged. The five-seed standard deviation therefore does not measure uncertainty from resampling the Clothing subset or its annotation process.

We use the terminal checkpoint, without selecting the best test epoch. For Tables~\ref{tab:conflict-elastic-cifar10-cn}--\ref{tab:broader-structured-results-cn} and the mechanism controls in Table~\ref{tab:mechanism-summary}, a single deterministic extraction produces training and test features for each checkpoint. All centroid readouts share this cache; only the labels used to fit centroids differ. Classification-head accuracy uses the same features.

There is no clean-training-label input to the Table~\ref{tab:broader-structured-results-cn} readouts. Means and sample standard deviations use all five completed runs, including the retained seed-42 checkpoints, which were re-evaluated with the common cache protocol. The six dataset/noise settings and ten methods give 300 distinct training results.

\subsection{Exact loss variants and coefficients}
\label{app:baseline-audit}
Let $p=\operatorname{softmax}(u)$ and $y$ denote the observed training label. CE is ordinary cross-entropy; NCE is $-\log p_y/(-\sum_k\log p_k)$, evaluated with log-softmax. RCE is $-\sum_k\bar p_k\log\bar q_k$, where $\bar p_k=\operatorname{clip}(p_k,10^{-7},1)$ and the one-hot target $\bar q$ is floored at $10^{-4}$. All sample losses are averaged over the minibatch.

\begin{table}[!htbp]
\centering\scriptsize
\caption{Fixed Table~\ref{tab:broader-structured-results-cn} loss variants. The $K\ne10$ column applies to both CIFAR-20 and Clothing1M-100K. Coefficients were held fixed for the additional seeds.}
\label{tab:loss-variants}
\setlength{\tabcolsep}{4pt}
\begin{tabular*}{\linewidth}{@{\extracolsep{\fill}}llll@{}}
\toprule
Method & Variant & $K=10$ & $K\ne10$\\
\midrule
CE & $-\log p_y$ & -- & --\\
GCE & $(1-\bar p_y^q)/q$ & $q=0.7$ & $q=0.7$\\
SCE & $a\,\mathrm{CE}+b\,\mathrm{RCE}$ & $(a,b)=(0.1,1)$ & $(6,0.1)$\\
APL & $a\,\mathrm{NCE}+b\,\mathrm{RCE}$ & $(1,1)$ & $(10,0.1)$\\
AEL & $\exp(-p_y/a)$ & $a=2.5$, scale 1 & same\\
ANL & $a\,\mathrm{NCE}+b\,\mathrm{NNCE}+c\|\theta\|_1$ & $(5,5,5\!\times\!10^{-5})$ & $(10,1,5\!\times\!10^{-7})$\\
JAL & $a\,\mathrm{NCE}+b\,\mathrm{AMSE}_{s}$ & $(a,b,s)=(1,1,30)$ & $(5,1,20)$\\
VBL & $a\,\mathrm{NCE}+b\,\mathrm{VCE}_{s}$ & $(1,10,4)$ & $(5,1,0.4)$\\
\bottomrule
\end{tabular*}
\end{table}

NNCE is $1-(A+\log\bar p_y)/\sum_k(A+\log\bar p_k)$ with $A=-\log(10^{-7})$. ANL applies the $\ell_1$ penalty to encoder and classifier parameters; this is the \texttt{ActiveNegativeLoss} (ANL\_CE) variant, without the entropy regulariser of ANL\_CE\_ER. JAL uses \texttt{NCEandAMSE}, with $\mathrm{AMSE}_s=K^{-1}\sum_k(p_k-s\,\mathbf{1}_{k=y})^2$; averaging includes \emph{both} examples and classes. VBL uses \texttt{NCEandVCE}, with $\mathrm{VCE}_s=-\log(p_y+s)$. Numerical denominator floors are $10^{-7}$ where used in the classification losses.

We compared loss values and gradients on 24 fixed-input fixtures (eight losses at $K=10,14,20$). All tested differences were zero at the fixture precision. CE used PyTorch's reference loss. GCE, SCE, APL, and AEL used the pinned ALFs reference implementations; ANL, JAL, and VBL used their respective author repositories. The pinned versions were \texttt{61245e9} (ALFs), \texttt{0c50009} (ANL), \texttt{2707438} (JAL), and \texttt{3f17816} (VBL). Additional source inspection checked APL's NCE+RCE definition against its author implementation. SCE uses stable PyTorch cross-entropy and clipped RCE probabilities, so exact equivalence to the original TensorFlow code at extreme probabilities is not asserted.

These checks cover the specified objectives and gradients, not every input or the original papers' complete training recipes. A shared backbone, normalised representation, optimisation budget, and fixed loss coefficients need not be optimal for every method. In particular, AEL's low five-seed accuracy persists despite the fixture checks; its cause has not been established. No additional score-driven coefficient search was performed. The table is therefore a comparison of the disclosed configurations, not a claim to reproduce each method's best published result.

\subsection{Parallel execution and result reporting}
The additional runs used PyTorch 2.8.0, torchvision 0.23.0, and CUDA 12.8 environments. Three new Clothing coding trials (Elastic seed 43 and MCR$^2$ seeds 43--44) used two GPUs with SyncBatchNorm and differentiable feature all-gather before computing the \emph{global} coding objective and conflict statistic. The other new coding trials used one GPU. Global batch size remained 400 on Clothing; separate per-device log-determinant objectives were not averaged. A numerical single-/two-GPU fixture checked loss, weight, parameter gradients, and BatchNorm buffers, with maximum gradient difference approximately $3.3\times10^{-7}$. This does not imply bit-identical stochastic trajectories across hardware or worker layouts.

All 240 new Table~\ref{tab:broader-structured-results-cn} results have 100 completed epochs, successful worker records, and a unique dataset/method/noise/seed identity. Matching completed runs were reused. One pre-first-epoch hardware failure was recovered with the same seed and contributes only one completed result. We also re-evaluated 79 existing checkpoints, including all 60 seed-42 Table~\ref{tab:broader-structured-results-cn} models, using cached features.

Table~\ref{tab:broader-structured-results-cn} reports the standard-test means and sample standard deviations over five seeds. For example, AEL on CIFAR-20 at $20\%$ noise has accuracy $12.22\pm1.68\%$, compared with $65.52\pm0.39\%$ for CE.

\section{Compression-weight controls and trajectories}
\label{app:adaptation-controls}
All Table~\ref{tab:conflict-elastic-cifar10-cn} controls use the same CIFAR-10 inputs, seed-42 model/noise settings, random crop (32 pixels, padding 8), horizontal flip, and tensor conversion. Evaluation uses tensor conversion without random crop or flip. The learning-rate reduction has factor $0.3$, patience 5, relative threshold $5\times10^{-4}$, and floor $10^{-5}$. After epoch 30, the stopping rule compares consecutive five-epoch loss windows and stops after five consecutive relative changes below $5\times10^{-4}$ while the learning rate is at most $10^{-4}$. The maximum is 100 epochs. All 27 configurations displayed in Table~\ref{tab:conflict-elastic-cifar10-cn} reach epoch 100.

The fixed $\lambda=0.5$ control is reported at every noise rate and is not chosen separately by test accuracy. This comparison does not establish superiority over other fixed weights or predetermined schedules. Because loss values determine scheduling, the realised learning-rate trajectories differ (Table~\ref{tab:realised-lr}); the present evidence does not isolate adaptation from this interaction. No additional random seeds or confirmation training are used for these controls.

\begin{figure}[!htbp]
\centering
\includegraphics[width=\linewidth]{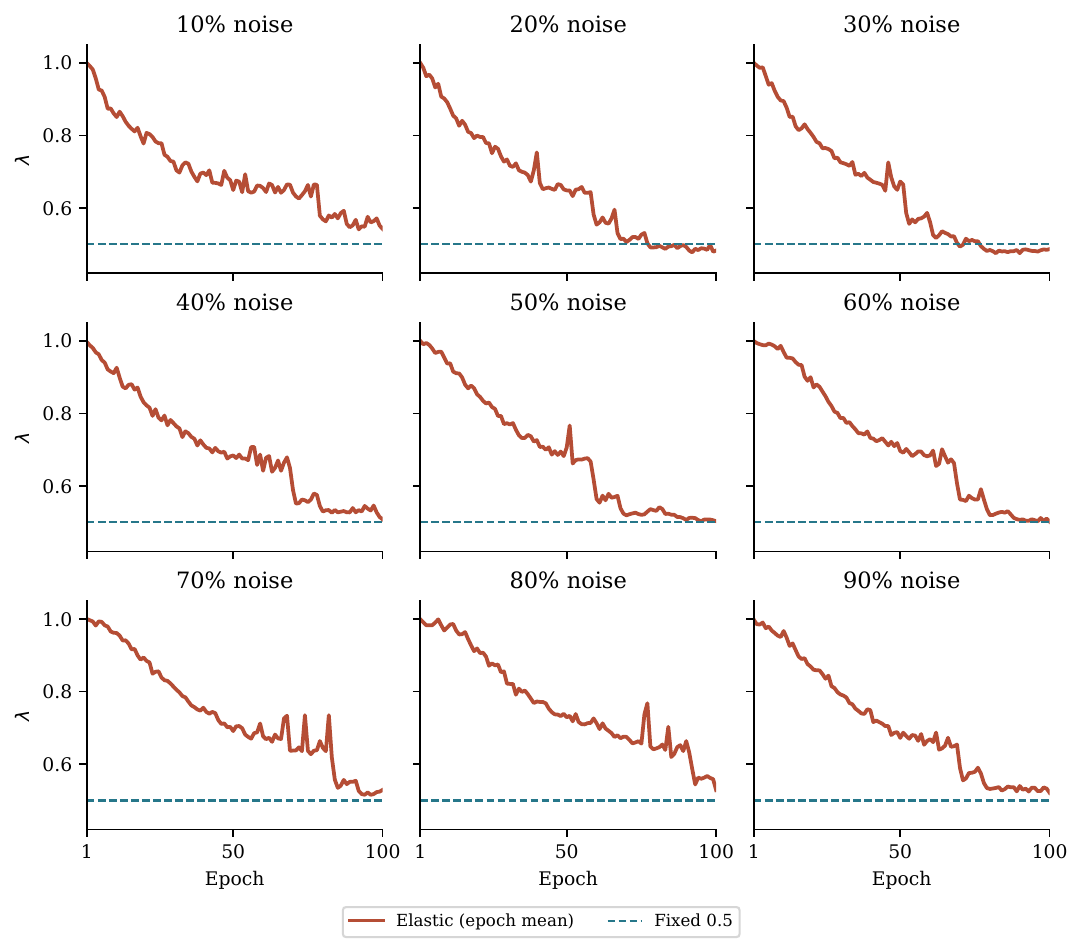}
\caption{All nine Elastic trajectories, with the fixed $\lambda=0.5$ reference. Elastic curves are epoch means of minibatch weights, summarised in Table~\ref{tab:lambda-summary}. A nonconstant trajectory does not by itself establish a performance advantage.}
\label{fig:lambda-trajectories}
\end{figure}
\begin{table}[!htbp]
\centering
\small
\setlength{\tabcolsep}{3pt}
\caption{Elastic compression weights: minibatch means within each epoch. Min/max are over epoch means, not individual minibatches. Each row is one seed-42 trajectory.}
\label{tab:lambda-summary}
\begin{tabular*}{\linewidth}{@{\extracolsep{\fill}}lrrrr@{}}
\toprule
Noise & Epoch 1 & Epoch 100 & Minimum & Maximum \\
\midrule
$10\%$ & $0.999$ & $0.542$ & $0.541$ & $0.999$ \\
$20\%$ & $0.999$ & $0.483$ & $0.478$ & $0.999$ \\
$30\%$ & $1.000$ & $0.487$ & $0.475$ & $1.000$ \\
$40\%$ & $0.997$ & $0.509$ & $0.509$ & $0.997$ \\
$50\%$ & $1.000$ & $0.503$ & $0.503$ & $1.000$ \\
$60\%$ & $0.999$ & $0.502$ & $0.502$ & $0.999$ \\
$70\%$ & $1.000$ & $0.529$ & $0.516$ & $1.000$ \\
$80\%$ & $0.999$ & $0.529$ & $0.529$ & $0.999$ \\
$90\%$ & $0.998$ & $0.521$ & $0.521$ & $0.998$ \\
\bottomrule
\end{tabular*}
\end{table}
\begin{table}[!htbp]
\centering
\scriptsize
\setlength{\tabcolsep}{3pt}
\caption{Learning rate used in the final epoch, in units of $10^{-5}$. The loss-based scheduler is shared, but realised schedules differ. All 27 displayed configurations reach epoch 100.}
\label{tab:realised-lr}
\begin{tabular*}{\linewidth}{@{\extracolsep{\fill}}l*{9}{r}@{}}
\toprule
Method & $10\%$ & $20\%$ & $30\%$ & $40\%$ & $50\%$ & $60\%$ & $70\%$ & $80\%$ & $90\%$ \\
\midrule
MCR$^2$ & $30.0$ & $100.0$ & $100.0$ & $100.0$ & $100.0$ & $100.0$ & $100.0$ & $100.0$ & $100.0$ \\
Fixed $\lambda=0.5$ & $100.0$ & $30.0$ & $100.0$ & $100.0$ & $100.0$ & $100.0$ & $100.0$ & $100.0$ & $100.0$ \\
Elastic Coding & $2.7$ & $1.0$ & $1.0$ & $2.7$ & $2.7$ & $2.7$ & $9.0$ & $9.0$ & $9.0$ \\
\bottomrule
\end{tabular*}
\end{table}

The matched-cache readouts preserve the distinction between label recovery and representation diagnostics. Elastic exceeds fixed $0.5$ in the clean probe at $9/9$ noise rates and in observed accuracy at $6/9$. All individual values appear in Table~\ref{tab:conflict-elastic-cifar10-cn}. Averages across rates are descriptive summaries of this chosen grid, not estimates from independent repeated trials. At severe corruption, a higher clean probe cannot substitute for classification using only the available labels.

\section{Connecting spectral competition and optimisation conflict}
\label{app:mechanism-controls}
\subsection{An exact counterexample and 36 fixed-feature controls}
The spectral criterion and the tangent conflict statistic measure different objects. Under exact balanced orthogonal isotropy, $\bm\Sigma_k=P_k/r$. The global inverse acts as a scalar on the union of class subspaces, and each observed-class inverse acts as a scalar on any one true-class subspace. Hence for $z\in\mathcal S_k$, both coding gradients are proportional to $z$, and their tangent projections vanish. This remains true when $q_{j\mid j}<q_{k\mid j}$ and $g_j<0$. Thus, losing clean-subspace dominance need not activate the controller. The unregularised ratio is then $0/0$ and undefined; the implemented stabilised ratio is zero and yields weight one.

We evaluate four geometries with $K=4$, rank $r=6$, ambient dimension $d=24$, and 1800 normalised examples per class. The coding precision is $\epsilon^2=d/(3\sqrt K)=4$. Exact isotropy uses repeated orthonormal basis vectors. Finite isotropy uses normalised Gaussian samples within mutually orthogonal class blocks. The anisotropic case scales Gaussian coordinates by factors evenly spaced from 1 to 4 before normalisation. The overlapping case adds $0.35$ times each block vector in the next cyclic block before normalisation. Each geometry uses seed 42 once.

For each geometry we include clean labels and dispersed/concentrated noise at $\eta\in\{0.2,0.5,0.7,0.85\}$: nine configurations per geometry, 36 in total. Dispersed flips divide the selected examples equally among the three wrong labels; concentrated flips go to the next class. The construction matches corruption rates and preserves exact block isotropy in the exact case. We log both tangent norms, the stabilised raw conflict, and the covariance-contribution gap. At $\eta=0.7$ under exact concentrated noise, the gap is $(1-2\eta)/6=-0.0667$, while both tangent norms and the stabilised conflict are zero. Finite isotropy, anisotropy, and overlap produce different relationships; none supplies a general implication from gap sign to conflict activation.

\begin{figure}[!htbp]
\centering
\includegraphics[width=\linewidth]{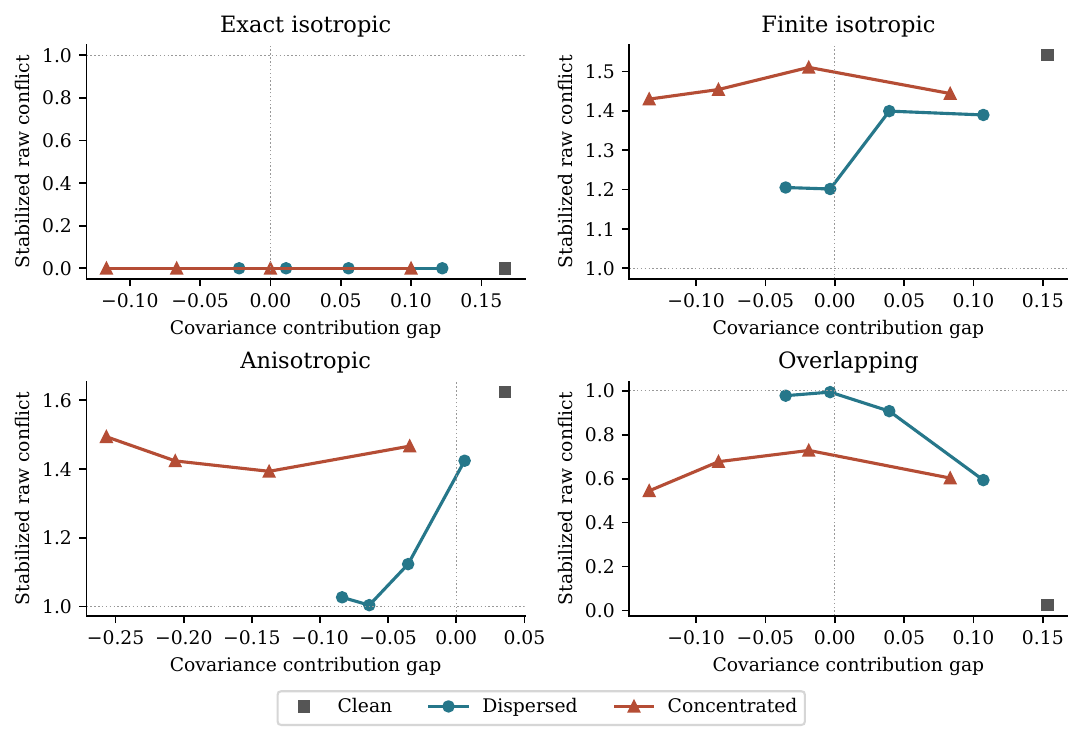}
\caption{All fixed-feature configurations. Lines join the prescribed corruption rates within each geometry/noise structure; they are not fitted relationships. The horizontal reference is the conflict threshold one, and the vertical reference is zero gap. Exact isotropy includes negative gaps with zero tangent conflict. Axis scales differ across panels.}
\label{fig:frozen-gap-conflict}
\end{figure}
\begin{table}[!htbp]
\centering
\small
\setlength{\tabcolsep}{3pt}
\caption{Fixed-feature diagnostics: exact isotropic. Each configuration is evaluated once; norms are Frobenius norms across examples.}
\label{tab:geometry-exact-isotropic}
\begin{tabular*}{\linewidth}{@{\extracolsep{\fill}}lrrrrr@{}}
\toprule
Noise & Rate & Gap & $\|G_E^{\tan}\|_F$ & $\|G_C^{\tan}\|_F$ & $\kappa^{\mathrm{opp}}$ \\
\midrule
Clean & $0\%$ & $0.1667$ & $0$ & $0$ & $0$ \\
Dispersed & $20\%$ & $0.1222$ & $0$ & $0$ & $0$ \\
Concentrated & $20\%$ & $0.1$ & $0$ & $0$ & $0$ \\
Dispersed & $50\%$ & $0.05556$ & $0$ & $0$ & $0$ \\
Concentrated & $50\%$ & $0$ & $0$ & $0$ & $0$ \\
Dispersed & $70\%$ & $0.01111$ & $0$ & $0$ & $0$ \\
Concentrated & $70\%$ & $-0.06667$ & $0$ & $0$ & $0$ \\
Dispersed & $85\%$ & $-0.02222$ & $0$ & $0$ & $0$ \\
Concentrated & $85\%$ & $-0.1167$ & $0$ & $0$ & $0$ \\
\bottomrule
\end{tabular*}
\end{table}
\begin{table}[!htbp]
\centering
\small
\setlength{\tabcolsep}{3pt}
\caption{Fixed-feature diagnostics: finite isotropic. Each configuration is evaluated once; norms are Frobenius norms across examples.}
\label{tab:geometry-finite-isotropic}
\begin{tabular*}{\linewidth}{@{\extracolsep{\fill}}lrrrrr@{}}
\toprule
Noise & Rate & Gap & $\|G_E^{\tan}\|_F$ & $\|G_C^{\tan}\|_F$ & $\kappa^{\mathrm{opp}}$ \\
\midrule
Clean & $0\%$ & $0.1534$ & $0.0005326$ & $0.0008339$ & $1.541$ \\
Dispersed & $20\%$ & $0.1071$ & $0.0005326$ & $0.0008432$ & $1.389$ \\
Concentrated & $20\%$ & $0.08323$ & $0.0005326$ & $0.000872$ & $1.444$ \\
Dispersed & $50\%$ & $0.03931$ & $0.0005326$ & $0.001001$ & $1.399$ \\
Concentrated & $50\%$ & $-0.0187$ & $0.0005326$ & $0.001011$ & $1.51$ \\
Dispersed & $70\%$ & $-0.003311$ & $0.0005326$ & $0.001004$ & $1.201$ \\
Concentrated & $70\%$ & $-0.08382$ & $0.0005326$ & $0.000968$ & $1.454$ \\
Dispersed & $85\%$ & $-0.03538$ & $0.0005326$ & $0.001016$ & $1.205$ \\
Concentrated & $85\%$ & $-0.1338$ & $0.0005326$ & $0.0008999$ & $1.43$ \\
\bottomrule
\end{tabular*}
\end{table}
\begin{table}[!htbp]
\centering
\small
\setlength{\tabcolsep}{3pt}
\caption{Fixed-feature diagnostics: anisotropic. Each configuration is evaluated once; norms are Frobenius norms across examples.}
\label{tab:geometry-anisotropic}
\begin{tabular*}{\linewidth}{@{\extracolsep{\fill}}lrrrrr@{}}
\toprule
Noise & Rate & Gap & $\|G_E^{\tan}\|_F$ & $\|G_C^{\tan}\|_F$ & $\kappa^{\mathrm{opp}}$ \\
\midrule
Clean & $0\%$ & $0.03556$ & $0.004588$ & $0.007514$ & $1.624$ \\
Dispersed & $20\%$ & $0.006086$ & $0.004588$ & $0.00658$ & $1.424$ \\
Concentrated & $20\%$ & $-0.03421$ & $0.004588$ & $0.006775$ & $1.467$ \\
Dispersed & $50\%$ & $-0.03536$ & $0.004588$ & $0.005203$ & $1.124$ \\
Concentrated & $50\%$ & $-0.1373$ & $0.004588$ & $0.006432$ & $1.393$ \\
Dispersed & $70\%$ & $-0.06387$ & $0.004588$ & $0.004667$ & $1.004$ \\
Concentrated & $70\%$ & $-0.2063$ & $0.004588$ & $0.006576$ & $1.424$ \\
Dispersed & $85\%$ & $-0.08379$ & $0.004588$ & $0.004774$ & $1.027$ \\
Concentrated & $85\%$ & $-0.2568$ & $0.004588$ & $0.00691$ & $1.494$ \\
\bottomrule
\end{tabular*}
\end{table}
\begin{table}[!htbp]
\centering
\small
\setlength{\tabcolsep}{3pt}
\caption{Fixed-feature diagnostics: overlapping. Each configuration is evaluated once; norms are Frobenius norms across examples.}
\label{tab:geometry-overlapping}
\begin{tabular*}{\linewidth}{@{\extracolsep{\fill}}lrrrrr@{}}
\toprule
Noise & Rate & Gap & $\|G_E^{\tan}\|_F$ & $\|G_C^{\tan}\|_F$ & $\kappa^{\mathrm{opp}}$ \\
\midrule
Clean & $0\%$ & $0.1534$ & $0.004377$ & $0.0008339$ & $0.02468$ \\
Dispersed & $20\%$ & $0.1071$ & $0.004377$ & $0.003404$ & $0.5935$ \\
Concentrated & $20\%$ & $0.08323$ & $0.004377$ & $0.003996$ & $0.6027$ \\
Dispersed & $50\%$ & $0.03931$ & $0.004377$ & $0.004332$ & $0.9072$ \\
Concentrated & $50\%$ & $-0.0187$ & $0.004377$ & $0.004802$ & $0.7286$ \\
Dispersed & $70\%$ & $-0.003311$ & $0.004377$ & $0.004452$ & $0.9938$ \\
Concentrated & $70\%$ & $-0.08382$ & $0.004377$ & $0.004477$ & $0.6773$ \\
Dispersed & $85\%$ & $-0.03538$ & $0.004377$ & $0.004454$ & $0.9776$ \\
Concentrated & $85\%$ & $-0.1338$ & $0.004377$ & $0.003639$ & $0.5447$ \\
\bottomrule
\end{tabular*}
\end{table}

\subsection{Six training controls with matched noise rates}
For each of MCR$^2$ and Elastic, we train once with clean labels, $50\%$ uniformly dispersed wrong-label flips, and $50\%$ one-rival cyclic flips. All six use CIFAR-10, model/noise seed 42, and the Table~\ref{tab:conflict-elastic-cifar10-cn} Adam/plateau protocol. Each completes 100 epochs. Training logs record raw conflict, its EMA, both tangent norms, and the weight; diagnostic calculations preserve random-number-generator states and do not alter the objective, scheduler, or weight rule.

The clean MCR$^2$ control in Table~\ref{tab:mechanism-summary} is a separate trained checkpoint from the retained low-noise baseline in Table~\ref{tab:low-rate-cyclic-cifar10-cn}. Its $88.26\%$ readout uses deterministic features; the earlier $88.13\%$ result uses augmented training features to construct centroids, as detailed in Section~\ref{sec:low-rate-cyclic-cifar10-cn}.

A fixed diagnostic subset contains 200 training images from each true class (2000 total, sampling seed 20261118), evaluated without augmentation at epoch 1 and every fifth epoch. For observed class $j$, let $n_j$ be its diagnostic sample count and define
\[
S_{k\to j}=\frac{1}{n_j}\sum_{i:\widetilde y_i=j,\,y_i=k}z_i z_i^\top,
\qquad
\widehat g_{j,r}=\lambda_r(S_{j\to j})-\max_{k\ne j}\lambda_1(S_{k\to j}).
\]
Here $\lambda_r$ is the $r$th largest eigenvalue. We report the mean over observed classes for all predeclared ranks $r\in\{1,5,10,20\}$. With nonorthogonal learned subspaces, this is a \emph{covariance-contribution proxy}, not the eigengap of the observed mixture and not a theorem about its leading eigenspace. Clean labels enter only this logging and the clean-centroid diagnostic.

\begin{table}[!htbp]
\centering
\scriptsize
\setlength{\tabcolsep}{3pt}
\caption{CIFAR-10 mechanism controls at epoch 100 (one seed each). Conflict and weight are epoch means; the gap is the class-averaged $r=1$ contribution proxy. Both test readouts use the same deterministic feature cache.}
\label{tab:mechanism-summary}
\begin{tabular*}{\linewidth}{@{\extracolsep{\fill}}llrrrrr@{}}
\toprule
Noise & Method & $\kappa^{\mathrm{opp}}$ & $\lambda$ & Gap & Observed (\%) & Clean (\%) \\
\midrule
Clean & MCR$^2$ & $1.369$ & $1.000$ & $0.857$ & $88.26$ & $88.26$ \\
Clean & Elastic Coding & $1.871$ & $0.536$ & $0.527$ & \cellcolor{black!5}$90.72$ & \cellcolor{black!5}$90.72$ \\
Dispersed & MCR$^2$ & $1.121$ & $1.000$ & $0.187$ & $63.74$ & $63.86$ \\
Dispersed & Elastic Coding & $1.689$ & $0.593$ & $0.156$ & \cellcolor{black!5}$72.78$ & \cellcolor{black!5}$73.07$ \\
Concentrated & MCR$^2$ & $1.279$ & $1.000$ & $-0.001$ & $34.97$ & $79.82$ \\
Concentrated & Elastic Coding & $2.044$ & $0.488$ & $-0.001$ & \cellcolor{black!5}$41.95$ & \cellcolor{black!5}$86.64$ \\
\bottomrule
\end{tabular*}
\end{table}
\begin{figure}[!htbp]
\centering
\includegraphics[width=\linewidth]{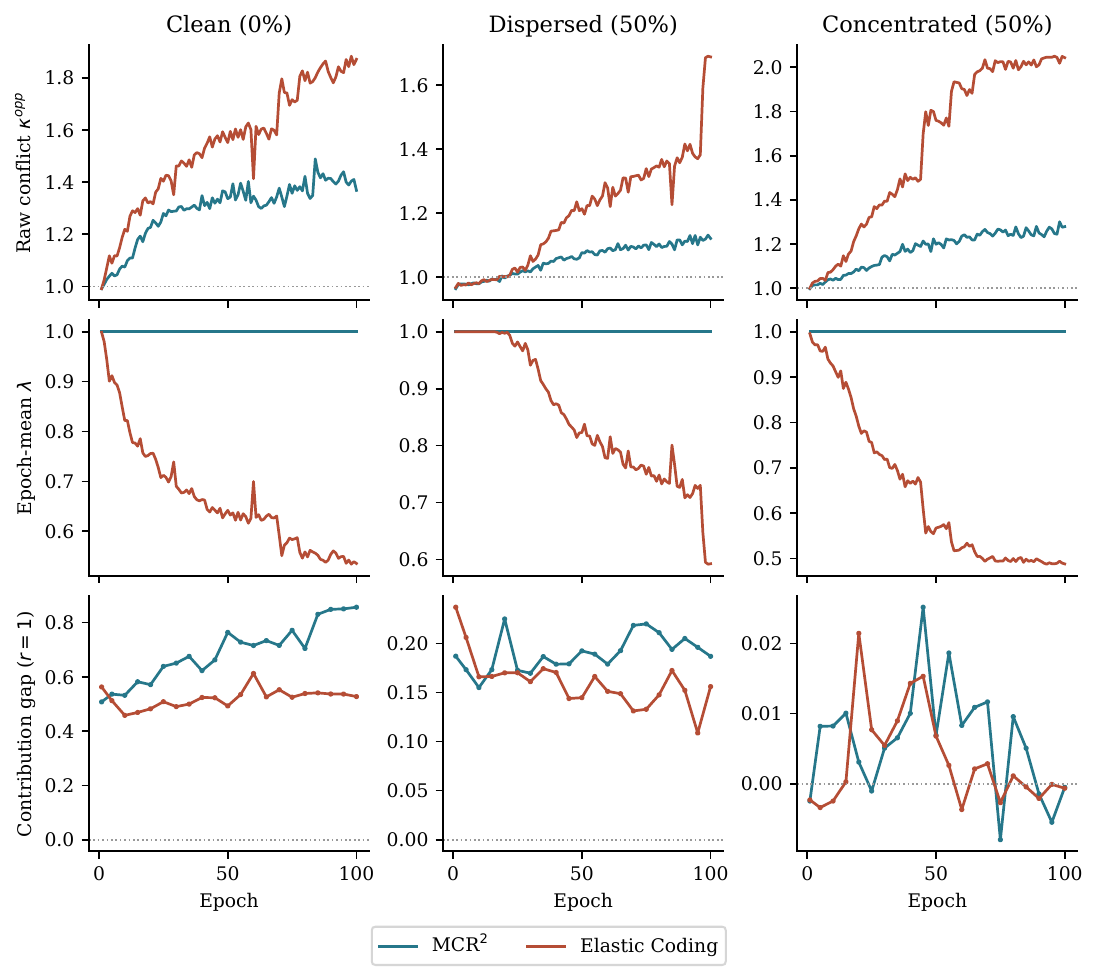}
\caption{Six single-run training controls. Top: raw conflict averaged over minibatches. Middle: epoch-mean compression weight. Bottom: the mean $r=1$ contribution-gap proxy on the fixed diagnostic subset. The curves are paired in time; the probe and the training minibatches are different samples. Vertical scales differ across panels.}
\label{fig:mechanism-training}
\end{figure}

The clean control rules out interpreting conflict as a noise-specific detector: Elastic ends with mean conflict $1.871$ and mean weight $0.536$ despite no label corruption. At the matched $50\%$ noise rate, concentrated errors yield a near-zero $r=1$ proxy, whereas dispersed errors retain positive values. However, MCR$^2$'s final raw conflict is lower under concentrated noise ($1.279$) than under clean labels ($1.369$). Higher proxy ranks can be negative even for dispersed noise. These observations do not support a universal monotone relation between the theoretical gap and the implemented signal.

\begin{figure}[!htbp]
\centering
\includegraphics[width=\linewidth]{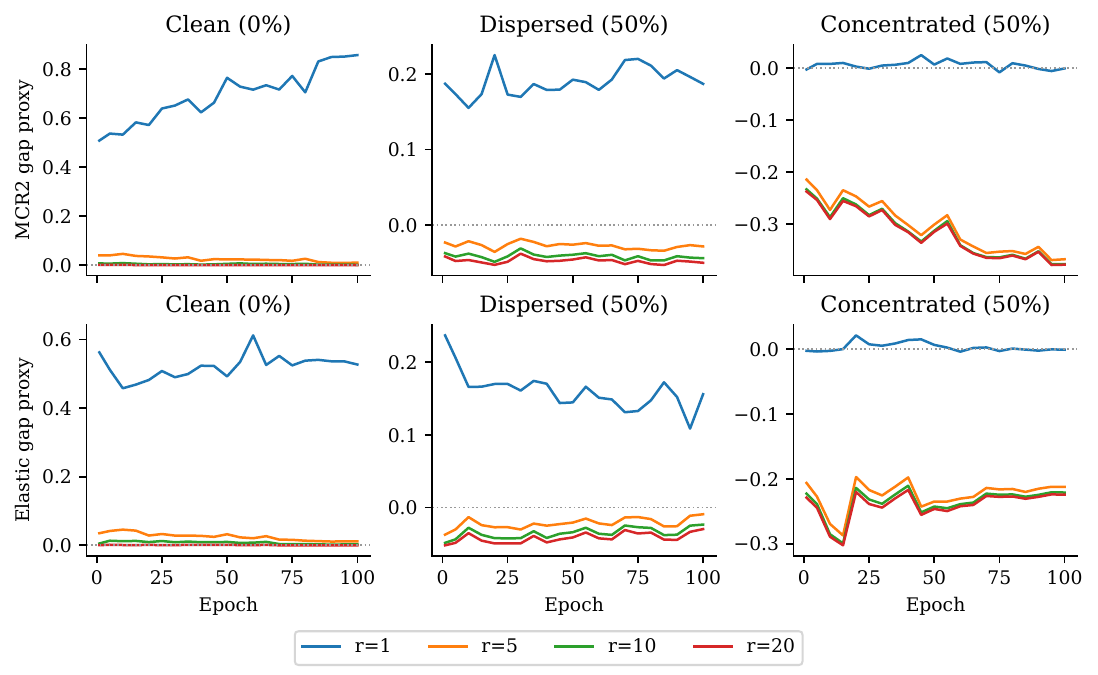}
\caption{All four predeclared contribution-gap proxy ranks in all six training runs. Rank dependence reflects the learned within-class spectrum. These proxies are not substituted for the idealised spectral theorem. Vertical scales differ across panels.}
\label{fig:mechanism-ranks}
\end{figure}
\begin{table}[!htbp]
\centering
\small
\setlength{\tabcolsep}{3pt}
\caption{Descriptive Pearson correlations between the contribution-gap proxy and the raw conflict epoch mean at the 21 logged diagnostic epochs. Each cell uses one training trajectory; temporal dependence prevents interpreting these as independent samples or causal evidence.}
\label{tab:mechanism-correlations}
\begin{tabular*}{\linewidth}{@{\extracolsep{\fill}}llrrrr@{}}
\toprule
Noise & Method & $r=1$ & $r=5$ & $r=10$ & $r=20$ \\
\midrule
Clean & MCR$^2$ & $+0.864$ & $-0.867$ & $-0.602$ & $-0.793$ \\
Clean & Elastic Coding & $+0.263$ & $-0.889$ & $-0.718$ & $-0.530$ \\
Dispersed & MCR$^2$ & $+0.495$ & $-0.417$ & $-0.331$ & $-0.318$ \\
Dispersed & Elastic Coding & $-0.605$ & $+0.654$ & $+0.674$ & $+0.686$ \\
Concentrated & MCR$^2$ & $-0.011$ & $-0.932$ & $-0.930$ & $-0.931$ \\
Concentrated & Elastic Coding & $-0.185$ & $+0.297$ & $+0.413$ & $+0.463$ \\
\bottomrule
\end{tabular*}
\end{table}

For completeness, Table~\ref{tab:mechanism-correlations} pairs the gap proxy with the raw-conflict epoch mean at all 21 diagnostic checkpoints. Signs vary with rank, noise structure, and training method. Temporal dependence and one run per condition preclude treating these observations as independent replications or evidence of a causal mechanism. The results delimit the claim: the controller responds to measured competition between objective updates, while the population spectrum describes fixed-feature class mixtures. Proposition~\ref{prop:elastic-control-cn} remains a bound only for its explicitly simplified rule, not a guarantee that the full EMA-and-floor procedure detects or repairs negative gaps.

\end{document}